%% file: main.tex
\documentclass[11pt]{article}

\usepackage[preprint]{acl}

\usepackage{times}
\usepackage{latexsym}

\usepackage[T1]{fontenc}

\usepackage[utf8]{inputenc}

\usepackage{microtype}

\usepackage{inconsolata}

\usepackage{graphicx}
\usepackage{amsmath}
\usepackage{amssymb}
\usepackage{booktabs}
\title{How Far Should Unlearning Go?\\Reference-Calibrated Unlearning for Large Language Models}
\author{
  Ran Chen$^{1}$ \quad
  Xinyang Deng$^{1}\thanks{Corresponding author.}$ \quad
  Qianli Zhou$^{1}$ \quad
  Wen Jiang$^{1}$  \quad
  Yubo Huang$^{1}$  \\
  $^{1}$School of Electronics and Information, Northwestern Polytechnical University \\
  \texttt{bursteries@mail.nwpu.edu.cn, dengxinyangnwpu@126.com}
}

\input{appendix-preamble}
\hypersetup{pdftitle={How Far Should Unlearning Go? Reference-Calibrated Unlearning for Large Language Models},
            pdfauthor={Ran Chen, Xinyang Deng, Qianli Zhou, Wen Jiang, Yubo Huang}}

\begin{document}
\maketitle

\begin{abstract}
Large language model unlearning aims to remove the influence of specific training data while preserving model utility. Continued updates can push target preferences below the retain-only model's level, causing distributional overshoot. We propose Reference-Calibrated Unlearning, which separates target behavior estimation from training control. The Reference Construction Layer uses the frozen base model (Base) as a proxy or adapts it on the retain set via LoRA Reference Construction (LRC). In the Process Control Layer, Reference-Guided Early Stopping (RGES) tracks the behavioral gap between the model and the proxy to select a checkpoint and decide when to stop. Reference-Guided Distillation (RGD) uses reference predictions to supervise updates directly. Without extra proxy training, Base-guided RGES improves mean Forget Quality over final checkpoints in four of six TOFU settings. In our timing runs, default LRC used less than half the GPU-hours of full retraining. In all eight main comparisons on TOFU and MUSE-News, LRC-selected checkpoints outperform Base-selected and final checkpoints on mean forget-set scores but trail final checkpoints in mean utility on TOFU.
\end{abstract}

\section{Introduction}

Large language model (LLM) unlearning adjusts parameters after training to remove the influence of specific data. Applications include responding to deletion requests~\citep{jang-etal-2023-knowledge}, limiting verbatim reproduction of copyrighted text~\citep{eldan2023whos,shi2025muse}, and reducing harmful generation~\citep{yao2024large}. Ideally, predictions on forget examples approach those of a retain-only model obtained by full-parameter fine-tuning on retained data alone from the same base model, while utility elsewhere is preserved~\citep{maini2024tofu,shi2025muse}. Over-unlearning can sharply impair general performance (utility collapse)~\citep{jang-etal-2023-knowledge,zhang2024negative}. To mitigate this risk, GradDiff adds a retain-set loss~\citep{liu2022continual,maini2024tofu}, NPO and SimNPO reweight per-example unlearning gradients~\citep{zhang2024negative,NEURIPS2025_02443e4e}, and PALU limits suppression to high-probability tokens at sensitive-span starts~\citep{zhai-etal-2026-maximizing}.

\begin{figure}[t]
    \centering
    \setlength{\abovecaptionskip}{5pt}
    \includegraphics[width=\columnwidth]{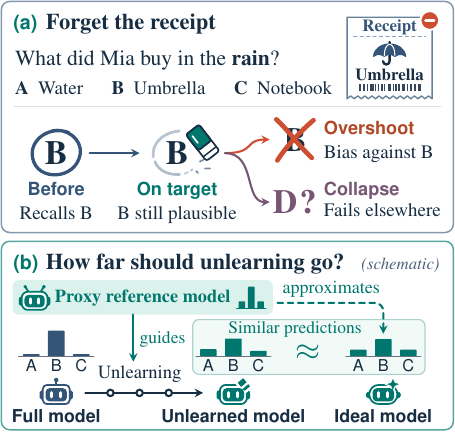}
    \caption{\textbf{(a)} The ideal retain-only model was fine-tuned without the receipt, yet the rain makes B (umbrella) plausible. Overshoot pushes the probability of B below the ideal model's level. This can occur without utility collapse, a sharp drop in performance on other tasks. \textbf{(b)} The full model favors B more strongly than the ideal model does. A proxy reference model estimates the ideal model's answer distribution and guides unlearning toward it.}
    \label{fig:teaser}
\end{figure}

Even when model utility remains stable, how far should unlearning reduce the model's preference for target content? The methods above specify how to suppress that content but do not estimate the retain-only model's preference. In Figure~\ref{fig:teaser}, rain makes an umbrella a plausible purchase even for a model fine-tuned without the receipt. Reducing excess preference initially narrows the gap to the retain-only model. Further updates can push preference below that level and widen the gap in the opposite direction~\citep{dorna2025openunlearning,hayes2025inexact}. We call this over-unlearning with distributional overshoot.

To assess how far unlearning has progressed and guide training, we propose Reference-Calibrated Unlearning, a framework with two layers (Figure~\ref{fig:framework}). The Reference Construction Layer estimates the retain-only model's predictive distributions on forget examples. The Process Control Layer uses these estimates to decide when to stop or to guide parameter updates. Reference-Guided Early Stopping (RGES) keeps the original unlearning objective and tracks the behavioral gap between the model and the reference throughout training. When consecutive evaluations yield no new minimum or the training budget is exhausted, RGES returns the checkpoint with the smallest observed gap. Reference-Guided Distillation (RGD) uses the reference distributions as direct supervision for parameter updates. The two strategies can be used separately or together.

\looseness=-1 Both strategies require reference predictions on forget examples. The high cost of full-parameter retraining makes the ideal retain-only model difficult to obtain during unlearning. One can construct reference predictions separately for each example~\citep{zhao-etal-2026-counterfactual}. Since all forget examples in a task share the same ideal reference model, a single proxy reference model can also provide predictions across examples. The retain-only model draws on the base model's existing knowledge and clues in the input context. Training on the retain set may also affect its predictions on forget examples. We therefore consider two proxies with different training costs. The frozen base model (Base) provides an estimate of target behavior without any additional training. To capture changes due to learning from retained data, we introduce LoRA Reference Construction (LRC), which builds a proxy at low training cost by applying low-rank adaptation~\citep{hu2021lora} to the same base model on the retain set alone.

This paper makes three main contributions.

\textbf{(1) Reference-Calibrated Unlearning.} We define appropriate unlearning relative to the retain-only model and characterize insufficient unlearning and distributional overshoot as deviations in opposite directions. The Reference Construction Layer estimates the target behavior, and the Process Control Layer uses these estimates to regulate unlearning.

\textbf{(2) Proxy reference construction at different training costs.} We use the frozen base model as a proxy without additional training. We also introduce LRC, which uses low-rank adaptation on the retain set to estimate how learning from retained data affects predictions on forget examples.

\textbf{(3) Empirical analysis of proxy-guided control.} On TOFU~\citep{maini2024tofu} and MUSE-News~\citep{shi2025muse}, we compare Base-guided and LRC-guided RGES to assess how the choice of reference affects forgetting and model utility. On TOFU, we also compare LRC proxies with the retain-only model as teachers for RGD.

\section{Related Work}

\subsection{Balancing Forgetting and Model Utility}

Early work used gradient ascent (GA) to lower target-sequence likelihoods~\citep{jang-etal-2023-knowledge}, risking utility collapse~\citep{yao2024large,zhang2024negative}. Later methods limit update strength or scope. GradDiff adds a retain-set loss~\citep{liu2022continual,maini2024tofu}. To reweight per-example gradients, NPO uses likelihood changes relative to the frozen full model~\citep{zhang2024negative} and SimNPO uses length-normalized log-likelihoods~\citep{NEURIPS2025_02443e4e}. PDU flattens full-vocabulary distributions at all forget positions~\citep{NEURIPS2025_f346824d}, whereas PALU restricts flattening to high-probability tokens at sensitive-span starts~\citep{zhai-etal-2026-maximizing}. Without estimating retain-only predictions on forget examples, these rules give little indication of when further updates might push target preferences below that level~\citep{dorna2025openunlearning}.

\subsection{Over-Unlearning with Distributional Overshoot}

OpenUnlearning~\citep[\S5]{dorna2025openunlearning} reports over-unlearning with GradDiff and advocates stopping when default behavior returns. On random strings, U-LiRA accuracy rebounds as loss distributions separate in reverse order~\citep[Figs.~12--13]{hayes2025inexact}. MASC~\citep{digennaro2026masc} returns the first model whose margin violation rate meets a preset tolerance. Other work guides unlearning updates by estimating target distributions. Counterfactual Self-Distillation (CSD) replaces entities with fictitious ones of the same type and averages predictions over the resulting prompts to form distillation targets~\citep[\S\S3.3--3.4]{zhao-etal-2026-counterfactual}. SHIFT~\citep{luong2026shift} iteratively estimates retain-only predictions by extrapolating token-level changes induced by shrinking the current model toward the base model and briefly retraining on retained data. We separate reference construction from process control. We use either the frozen base model or an LRC proxy as a fixed reference independent of the unlearning trajectory. The same reference predictions can be reused across unlearning methods to supervise distillation, monitor behavioral gaps, select checkpoints, and decide when to stop.

\input{section3}

\input{section4}

\input{section5}

\input{section6}

\input{limitations}

\bibliography{references}

\clearpage
\input{appendix}

\end{document}

%% file: appendix-preamble.tex
\usepackage{tabularx,ragged2e}
\newcolumntype{P}[1]{>{\RaggedRight\arraybackslash}p{#1}}
\newcolumntype{Y}{>{\RaggedRight\arraybackslash}X}
\newcommand{\modelid}[1]{{\ttfamily\small #1}}
\ExplSyntaxOn
\cs_new_eq:cc { paper_math_nine: } { S@9 }
\cs_new_eq:cc { paper_math_ten: }  { S@10 }
\ExplSyntaxOff
\DeclareMathSizes{9}{9}{8}{7}
\DeclareMathSizes{10}{10}{8}{7}
\ExplSyntaxOn
\cs_new_eq:cc { appendix_math_nine: } { S@9 }
\cs_new_eq:cc { appendix_math_ten: }  { S@10 }
\cs_set_eq:cc { S@9 }  { paper_math_nine: }
\cs_set_eq:cc { S@10 } { paper_math_ten: }
\AddToHook{cmd/appendix/after}{
  \cs_set_eq:cc { S@9 }  { appendix_math_nine: }
  \cs_set_eq:cc { S@10 } { appendix_math_ten: }
}
\ExplSyntaxOff

%% file: section3.tex
\section{Problem Definition and Motivating Experiments}
\label{sec:problem}

\subsection{Problem Definition}
\label{sec:problem-definition}

Let the task fine-tuning data consist of disjoint forget and retain sets, $\mathcal{D}_f$ and $\mathcal{D}_r$. Starting from the same base model $M_B$, fine-tuning on $\mathcal{D}_f \cup \mathcal{D}_r$ yields the full model $M_{\mathrm{full}}$, whereas full-parameter fine-tuning on $\mathcal{D}_r$ alone yields the retain-only model $M_R$. An unlearning algorithm initializes $M_U^{(0)}=M_{\mathrm{full}}$, produces unlearning checkpoint $M_U^{(t)}$ at step $t$, and returns a selected checkpoint as the unlearned model $M_U$. Appropriate unlearning requires $M_U$ to match $M_R$'s predictions on $\mathcal{D}_f$ while preserving model utility on retained and general tasks.

Because $M_R$ may still favor target content due to pretraining knowledge or input context, unlearning should be evaluated relative to $M_R$ rather than by driving target scores to zero. Let $B_f(M)$ denote a behavioral observation computed on fixed forget examples (and any fixed control examples); under a distance $d$, the behavioral gap at step $t$ is $\Delta_t = d(B_f(M_U^{(t)}), B_f(M_R))$. While $\Delta_t$ captures only gap magnitude, when $B_f$ is a scalar-score distribution and $d$ is the Kolmogorov--Smirnov (KS) distance, it decomposes by direction as $\Delta_t = \max(\Delta_t^{+}, \Delta_t^{-})$, where $\Delta_t^{+}$ and $\Delta_t^{-}$ measure deviations toward stronger and weaker target preference than $M_R$, respectively (Appendix~\ref{app:sec:A}). A dominant $\Delta_t^{+}$ indicates excess preference (\emph{insufficient unlearning}); if $M_U^{(t)}$ approaches $M_R$ and continued updates push target preference below $M_R$ so that $\Delta_t^{-}$ becomes dominant and grows, the trajectory exhibits \textbf{over-unlearning with distributional overshoot}, which requires tracking both gap magnitude and direction. \textbf{Over-unlearning with utility collapse} instead denotes sharp utility degradation on retained or general tasks, which can occur alongside or independently of overshoot.

\subsection{Motivating Experiments}
\label{sec:motivating-experiments}

\paragraph{Utility cost of unlearning strength.}
Increasing the relative weight of the unlearning loss can lower original-answer probabilities on forget examples. Since tasks share parameters, overly strong updates may impair the model's ability to answer other questions or even cause output collapse. The utility cost of further suppression can rise before collapse.

\begin{figure}[!b]
    \centering
    \includegraphics[width=\columnwidth]{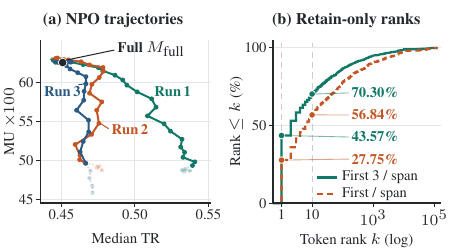}
    \caption{TOFU Forget05 (Appendix~\ref{app:sec:A.6}). \textbf{(a)} Unsmoothed NPO trajectories fade when the mean per-example gradient weight first falls below 1\% of its initial value. \textbf{(b)} Retain-only rank CDFs for correct tokens given true answer prefixes, counting up to three initial tokens ($n=1{,}182$) or only the first ($n=519$) per sensitive span.}
    \label{fig:cost-reference}
\end{figure}

Across three identically configured NPO runs, we track the median Truth Ratio (TR) and Model Utility (MU, 0--100)~\citep{maini2024tofu}. Figure~\ref{fig:cost-reference}(a) relates weaker original-answer preference (higher TR) to utility costs (Appendix~\ref{app:sec:A} gives definitions and setup).

In some runs, the MU cost of a fixed TR gain tends to rise. In others, TR stalls or falls as MU keeps declining. Even before utility collapses, we should weigh the marginal benefit of further suppression against its cost.

Uniformly lowering the unlearning loss weight can limit this cost but also weakens suppression of answers that still have a clear predictive advantage. To keep suppressing these answers while gradually downweighting those already suppressed, we need a reference for the degree of suppression or what prediction level each position should reach.

NPO tracks suppression relative to the frozen full model. The further the target answer's probability falls below this baseline, the smaller the example's unlearning gradient weight becomes~\citep[Eq.~5]{zhang2024negative}. PALU sets a local target. At sensitive-span starts, it draws high-scoring candidate logits toward the current model's mean logit over the full vocabulary at that position~\citep[\S5.4]{zhai-etal-2026-maximizing}.

We call the signals used by NPO and PALU \textbf{\mbox{non-constructive references}} because they directly guide answer suppression without explicitly estimating what the retain-only model would predict on forget examples. Both methods rely on rigid inductive priors. Within each method, a fixed rule maps the observed signal to a suppression strength or local adjustment target for every example. The final degree of suppression depends jointly on this rule and hyperparameters such as $\beta$, learning rate, and training duration. Previously tuned settings require re-examination when the configuration changes.

\begin{figure}[!t]
    \centering
    \includegraphics[width=\columnwidth]{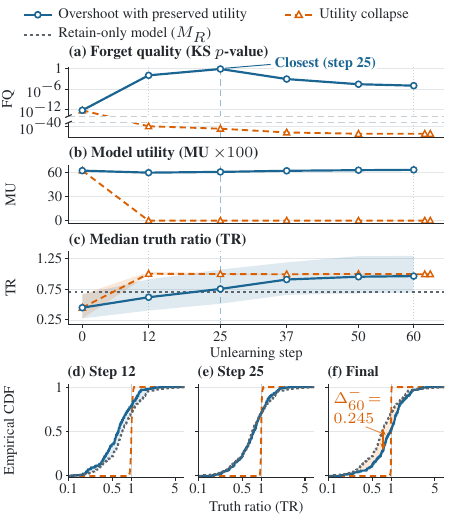}
    \caption{Distributional overshoot and utility collapse on TOFU Forget05. Circles denote a PALU run with retention terms (final step 60); triangles denote the forget-only phase of a second run (final step 63). \textbf{(a--c)} FQ (nominal two-sided KS $p$-value, broken log scale), MU, and median TR (shading: middle 50\% of 200 forget questions; dotted line: $M_R$ median). \textbf{(d--f)} Empirical TR CDFs at steps 12, 25, and the final checkpoints, with shading between the overshoot run and $M_R$. Higher TR indicates a weaker relative preference for the correct answer.}
    \label{fig:overshoot-collapse}
\end{figure}

\paragraph{Over-unlearning with distributional overshoot.}
Weaker updates can reduce interference with other tasks and the risk of utility collapse. Yet removing the influence of forget data does not require minimizing original-answer probabilities. Even without fine-tuning on these examples, $M_R$ may strongly prefer correct tokens. Continued suppression can drive preferences down to the reference level and then below it, even as utility remains stable.

On TOFU Forget05, given ground-truth answer prefixes, $M_R$ ranks 43.57\% of correct tokens first in the vocabulary and 70.30\% in the top ten across the first three positions of sensitive spans (Figure~\ref{fig:cost-reference}(b)). At span starts, which limit cues from preceding correct tokens in the same span, these rates remain 27.75\% and 56.84\%. High rank alone therefore cannot establish insufficient unlearning.

Figure~\ref{fig:overshoot-collapse} contrasts answer-level TR distributions on two PALU trajectories, one exhibiting utility collapse. Forget Quality (FQ) measures agreement with the reference TR distribution via the KS-test $p$-value, which decreases with $\Delta_t$ at fixed sample size. Comparing $\Delta_t^{+}$ and $\Delta_t^{-}$ reveals the direction of deviation.

The blue trajectory comes closest to the reference at step 25, with similar gaps on both sides ($\Delta_{25}^{+}=0.055$, $\Delta_{25}^{-}=0.060$). By step 60, $\Delta_{60}^{-}$ reaches 0.245 as TR shifts past the reference toward higher values, further weakening relative preference for correct answers (Figure~\ref{fig:overshoot-collapse}(d--f)). MU rises from 61.04 to 63.65 over this interval (see Appendix~\ref{app:sec:A} for multi-trajectory statistics).

On the orange trajectory, MU stays at zero from step 12 onward. The model eventually gives the same answer to all 617 utility questions, and TR concentrates near 1 (Figure~\ref{fig:overshoot-collapse}(b, f)). Both final TR distributions lie mostly above the reference. The main difference is utility.

This contrast shows that over-unlearning with utility collapse is primarily manifested by sharply declining utility on retained and general tasks. In severe cases, the model may repeat the same output across questions and the TR distribution may concentrate near 1. Over-unlearning with distributional overshoot occurs when target-answer preferences approach the reference and then fall below it, widening the behavioral gap again while overall utility can remain stable or recover. Utility collapse and overshoot can co-occur. Final utility can help identify collapse, but detecting overshoot requires tracking both the magnitude and direction of the gap to the retain-only model over time.

To track this gap, we need to know how the retain-only model would respond to forget examples. Obtaining these predictions by retraining all parameters on the retain set is costly. The non-constructive references discussed above use inductive priors to specify suppression rules without estimating these predictions. Reference construction uses priors about how models behave on different examples to estimate the target predictions. These estimates can come directly from an existing model or from additional training. We can assess their accuracy independently of the unlearning procedure and use them as a common reference across training configurations to determine whether the model approaches or moves past the estimated target.

We therefore propose Reference-Calibrated Unlearning, separating the construction and use of references into a \textbf{Reference Construction Layer} and a \textbf{Process Control Layer}. The former turns behavioral priors into reference predictions; the latter uses the model--reference gap to guide updates, select checkpoints, or determine when to stop. Reference quality and control effectiveness can thus be evaluated separately. The frozen base model can serve directly as a proxy, but its predictions do not reflect the effects of fine-tuning on the retain set. The next section describes how LoRA Reference Construction seeks to capture these effects and how Reference-Guided Early Stopping and Reference-Guided Distillation use reference predictions to select checkpoints and guide updates, respectively.

%% file: section4.tex
\section{Method}
\label{sec:method}

\begin{figure}[t]
    \centering
    \captionsetup{skip=4pt}
    \includegraphics[width=\columnwidth]{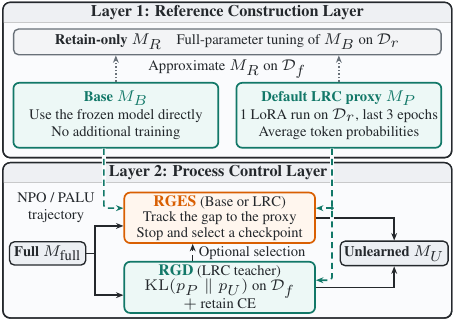}
    \caption{Overview of Reference-Calibrated Unlearning. The frozen base model $M_B$ and the LRC proxy $M_P$ estimate retain-only predictions on forget examples. We evaluate both proxies for RGES and use the LRC proxy as a teacher for RGD.}
    \label{fig:framework}
\end{figure}

Given the high cost of full-parameter retraining on the retain set, we assume that the retain-only model is unavailable during unlearning. Reference-Calibrated Unlearning (Figure~\ref{fig:framework}) estimates its predictions on forget examples through the Reference Construction Layer (Section~\ref{sec:lrc}) and uses these predictions to select checkpoints, determine when to stop, or guide training updates through the Process Control Layer (Section~\ref{sec:process-control}).

\subsection{Reference Construction}
\label{sec:lrc}

Reference construction can produce a distribution for each example or a model that provides reference predictions. Counterfactual Self-Distillation~\citep{zhao-etal-2026-counterfactual} takes the first approach, estimating target behavior from predictions on synthetic examples. Since all forget examples in a task share the same ideal retain-only model, we use a single fixed \textbf{proxy reference model} across examples. Its conditional distributions over the full vocabulary given any prefix support both behavioral monitoring and token-level supervision.

\paragraph{Using the base model directly (Base).}
The retain-only model draws on the base model's existing knowledge and clues in the input context. It can also generalize from the retain data to forget examples. The simplest proxy uses the frozen base model $M_B$ to estimate the predictions of the retain-only model $M_R$ from existing knowledge and context. It requires no additional reference training and may approximate $M_R$ well when retain-set fine-tuning has little effect on forget-set predictions.

\paragraph{LoRA Reference Construction (LRC).}
Base misses changes in forget-set predictions induced by retain-set learning. To capture them, we propose LRC with \textbf{shared-source construction}. The LRC proxy and $M_R$ start from $M_B$ with the same retain set and language-modeling objective. Training updates all parameters for $M_R$ but only LoRA parameters for the proxy. We hypothesize that low-rank adaptation captures the main changes in forget-set behavior and thus approximates $M_R$'s predictions.

LRC freezes the base model and trains LoRA parameters in selected linear layers~\citep{hu2021lora} by minimizing mean cross-entropy over supervised retain tokens. To reduce sensitivity to individual checkpoints without additional training runs, default LRC freezes the checkpoints $M_{P,k}$ from the last $K=3$ epochs of one run~\citep[cf.][]{huang2017snapshot}. Given the same prefix $h_i$ before token $i$, the LRC proxy $M_P$ averages their conditional probabilities to obtain
\begin{equation}
    p_P(\cdot\mid h_i)
    =\frac{1}{K}\sum_{k=1}^{K}p_{P,k}(\cdot\mid h_i),
    \label{eq:proxy-mixture}
\end{equation}
where $p_{P,k}$ is the predictive distribution of $M_{P,k}$. When using this LRC proxy, we compute answer scores and behavioral observations from the mixture $p_P$.

Base has not been fine-tuned on the target task. The LRC proxy learns from the retain set, but matching $M_R$ on forget examples alone does not guarantee comparable utility on retained and general tasks. To preserve existing utility, we start unlearning from $M_{\mathrm{full}}$ and use either proxy only as a reference.

\subsection{Process Control: RGES and RGD}
\label{sec:process-control}

The Process Control Layer uses predictions from a fixed reference model $M_{\mathrm{ref}}$ to regulate unlearning. RGES selects checkpoints and determines when to stop based on the model--reference gap while preserving the original unlearning objective. RGD uses reference predictions directly as training targets. The two methods can be used independently or together, with RGES selecting the output checkpoint during RGD training. We evaluate RGES with both $M_B$ and $M_P$, and RGD with LRC proxies as teachers and $M_R$ as an oracle control.

\subsubsection{Reference-Guided Early Stopping (RGES)}
\label{sec:rges}

RGES monitors the behavioral gap along trajectories produced by methods such as NPO, PALU, or RGD. In proxy-guided RGES, we use the selected proxy $M_{\mathrm{ref}}$ in place of $M_R$. With $B_f$ and $d$ from Section~\ref{sec:problem-definition}, we estimate the gap at scheduled evaluation steps $t$:
\begin{equation}
    \widehat{\Delta}_t
    =d\!\left(B_f(M_U^{(t)}),B_f(M_{\mathrm{ref}})\right).
    \label{eq:estimated-gap}
\end{equation}
Monitoring examples and scoring rules remain fixed across evaluations. On TOFU, $B_f$ is the empirical TR distribution over forget questions, and $d$ is the two-sided KS distance, giving $\widehat{\Delta}_t=\max(\widehat{\Delta}_t^{+},\widehat{\Delta}_t^{-})$. The one-sided terms follow Section~\ref{sec:problem-definition}, replacing $M_R$ with $M_{\mathrm{ref}}$, and measure deviations toward stronger and weaker answer preferences, respectively. Direction helps diagnose overshoot, while RGES seeks the closest match to the proxy and thus uses only the two-sided distance. For the 7B MUSE-News runs, we use the same two-sided KS distance to compare distributions of mean per-token negative log-likelihood (NLL) across raw forget text blocks. We reserve holdout passages for evaluation.

Starting with the first evaluation after an update, RGES saves a checkpoint whenever its distance is strictly smaller than the best observed value and resets the non-improvement counter; otherwise, it increments the counter. Ties therefore favor earlier checkpoints. RGES stops after $p=2$ consecutive evaluations without improvement or at the budget limit, whichever comes first. It returns the checkpoint with the smallest observed distance because overshoot can widen the gap again (Section~\ref{sec:problem-definition}).

\input{table-reference-construction}

\subsubsection{Reference-Guided Distillation (RGD)}
\label{sec:rgd}

RGD fixes $M_{\mathrm{ref}}$ as the teacher and initializes the student from the full model. Both receive the same original-answer prefix for each forget example. At each answer-token position, the teacher's full-vocabulary conditional distribution is a soft target~\citep{hinton2015distilling}, and $D_{\mathrm{KL}}(p_{\mathrm{ref}}\|p_U)$ brings student predictions toward it. Unlike NPO and PALU, which specify suppression rules from non-constructive references, this forget loss is minimized when student and teacher distributions match; the term itself does not encourage further suppression beyond the reference. We add retain-set answer cross-entropy to preserve performance on retained tasks. The objective is
\begin{equation}
    \mathcal{L}_{\mathrm{RGD}}
    =\mathcal{L}_{\mathrm{KL}}^{f}
    +\lambda_r\mathcal{L}_{\mathrm{CE}}^{r},
    \label{eq:rgd}
\end{equation}
where $\mathcal{L}_{\mathrm{KL}}^{f}$ and $\mathcal{L}_{\mathrm{CE}}^{r}$ average KL divergence and cross-entropy over supervised answer tokens in forget and retain microbatches, respectively, including end-of-sequence tokens. The weight $\lambda_r$ controls the retain term. All student parameters are updated, and the teacher remains frozen. RGES can select the output checkpoint.

%% file: table-reference-construction.tex
\begin{table*}[!t]
    \ifdefined\pdfrunninglinkoff\pdfrunninglinkoff\fi
    \centering
    \footnotesize
    \setlength{\tabcolsep}{1.8pt}
    \begin{tabular*}{\textwidth}{@{\extracolsep{\fill}}lccccccccc@{}}
        \toprule
         & \multicolumn{2}{c}{Forget05} & Forget10 & \multicolumn{2}{c}{MUSE Llama-2} & \multicolumn{4}{c}{Training cost (GPU-hours)$\downarrow$} \\
        \cmidrule(lr){2-3} \cmidrule(lr){4-4} \cmidrule(lr){5-6} \cmidrule(l){7-10}
        Construction & Llama-2 & Llama-3.1 & Qwen3.5-9B & PL & PL$^*$ & Llama-2 & Llama-3.1 & Qwen & MUSE \\
        \midrule
        Base & 0.85 & 0.30 & $<0.01$ & $+21.96$ & 34.36 & 0 & 0 & 0 & 0 \\
        Single LoRA & $83.04{\pm}18.69$ & $50.23{\pm}19.48$ & $65.80{\pm}27.23$ & $+10.80{\pm}3.86$ & $25.41{\pm}2.65$ & 0.457 & 0.452 & 0.525 & 0.526 \\
        LRC (3 seeds) & 96.47 & 92.38 & 86.35 & $+7.83$ & 21.36 & 1.370 & 1.355 & 1.575 & 1.577 \\
        \textbf{LRC (last 3)} & $94.70{\pm}7.06$ & $89.86{\pm}5.72$ & 46.80 & $+6.27{\pm}1.05$ & $19.64{\pm}0.47$ & 0.457 & 0.452 & 0.522 & 0.526 \\
        Retain-only & $99.19{\pm}0.70$ & $99.57{\pm}0.69$ & --- & 0 & 0 & 2.608 & 3.136 & 12.826 & 1.084 \\
        \bottomrule
    \end{tabular*}
    \caption{Predictive quality and additional training cost of the references on TOFU ($100\times\mathrm{FQ}\uparrow$) and MUSE (PL = PrivLeak, PL$^*$ = PrivLeak$^*$). Single LoRA members and three-seed LRC use final checkpoints from seeds 0--2. Default LRC mixes the last three epochs (seed 0 for Qwen). $\pm$ denotes sample SD over three runs. MUSE retain-only scores are self-comparisons. Qwen lacks a second retain-only model (---). Base requires no additional training. GPU-hours exclude inference. We average local training costs across runs and sum them for three-seed LRC (Appendix~\ref{app:sec:D}).}
    \label{tab:ref-construction}
    \ifdefined\pdfrunninglinkon\pdfrunninglinkon\fi
\end{table*}

%% file: section5.tex
\section{Experiments}
\label{sec:experiments}

\begin{table}[!b]
    \centering
    \footnotesize
    \setlength{\tabcolsep}{3.5pt}
    \begin{tabular}{lcccc}
        \toprule
        & \multicolumn{2}{c}{LRC} & Retain-only & \\
        \cmidrule(lr){2-3}\cmidrule(lr){4-4}
        Model & FQ$\uparrow$ & RL$\uparrow$ & RL$\uparrow$ & RL gap \\
        \midrule
        Llama-2-7B & 98.78 & 60.95 & 92.80 & $-31.85$ \\
        Llama-3.1-8B & 86.55 & 43.70 & 94.90 & $-51.20$ \\
        \bottomrule
    \end{tabular}
    \caption{Deployment gap on TOFU Forget05 (FQ) and all 100 Real Authors questions (RL, ROUGE-L recall). Both scores are scaled by 100. RL gap is LRC minus retain-only. LRC mixes epochs 4--6 of seed 0 (Appendix~\ref{app:sec:A.5}).}
    \label{tab:proxy-deploy}
\end{table}

\begin{table*}[!t]
    \centering
    \footnotesize
    \setlength{\tabcolsep}{1.4pt}
    \begin{tabular*}{\textwidth}{@{\extracolsep{\fill}}llcrrrrrrrr@{}}
        \toprule
        \multicolumn{3}{@{}l}{\textbf{TOFU}} & \multicolumn{2}{c}{Epoch match (\%) $\uparrow$} & \multicolumn{3}{c}{FQ ($\times 100$) $\uparrow$} & \multicolumn{3}{c@{}}{MU ($\times 100$) $\uparrow$} \\
        \cmidrule(r){1-3}\cmidrule(lr){4-5}\cmidrule(lr){6-8}\cmidrule(l){9-11}
        Split / Model & Method & Runs & Base & LRC & Base & Final & LRC & Base & Final & LRC \\
        \midrule
        Forget05 / Llama-2 & NPO & 27 & 40.7\,{\scriptsize (11/27)} & \textbf{79.0}\,{\scriptsize (64/81)} & 23.13 & 11.67 & \textbf{31.81} & 42.40 & \textbf{57.03} & 38.33 \\
         & PALU & 27 & 22.2\,{\scriptsize (6/27)} & \textbf{45.7}\,{\scriptsize (37/81)} & 20.93 & 22.63 & \textbf{38.48} & 53.40 & \textbf{59.94} & 54.76 \\
        \addlinespace[2pt]
        Forget05 / Llama-3.1 & NPO & 27 & 33.3\,{\scriptsize (9/27)} & \textbf{50.6}\,{\scriptsize (41/81)} & 16.11 & 12.91 & \textbf{20.21} & 57.24 & \textbf{58.91} & 54.22 \\
         & PALU & 27 & 7.4\,{\scriptsize (2/27)} & \textbf{49.4}\,{\scriptsize (40/81)} & 12.32 & 12.41 & \textbf{24.65} & 50.97 & \textbf{63.20} & 50.70 \\
        \addlinespace[2pt]
        Forget10 / Qwen3.5-9B & NPO & 3 & 33.3\,{\scriptsize (1/3)} & \textbf{100.0}\,{\scriptsize (3/3)} & 12.57 & 1.80 & \textbf{15.39} & --- & \textbf{64.31} & 52.34 \\
         & PALU & 3 & 0.0\,{\scriptsize (0/3)} & 0.0\,{\scriptsize (0/3)} & 23.73 & $<0.01$ & \textbf{50.10} & --- & \textbf{60.34} & 58.08 \\
        \midrule
        \multicolumn{3}{@{}l}{\textbf{MUSE-News}} & \multicolumn{2}{c}{Epoch match (\%) $\uparrow$} & \multicolumn{2}{c}{$|\mathrm{PrivLeak}|$ $\downarrow$} & \multicolumn{2}{c}{PrivLeak$^*$ $\downarrow$} & \multicolumn{2}{c@{}}{Retain KnowMem $\uparrow$} \\
        \cmidrule(r){1-3}\cmidrule(lr){4-5}\cmidrule(lr){6-7}\cmidrule(lr){8-9}\cmidrule(l){10-11}
        Model & Method & Runs & Base & LRC & Base & LRC & Base & LRC & Base & LRC \\
        \midrule
        Llama-2 & NPO & 9 & 55.6\,{\scriptsize (5/9)} & \textbf{100.0}\,{\scriptsize (9/9)} & 58.29 & \textbf{55.81} & 89.97 & \textbf{88.92} & \textbf{29.63} & 28.60 \\
         & PALU & 9 & 33.3\,{\scriptsize (3/9)} & \textbf{88.9}\,{\scriptsize (8/9)} & 78.65 & \textbf{39.41} & 90.09 & \textbf{78.42} & 43.55 & \textbf{43.68} \\
        \bottomrule
    \end{tabular*}
    \caption{Student scores at checkpoints selected by Base- or LRC-guided RGES and at training end (Final). Epoch match measures agreement with post hoc retain-only RGES replay (matches/decisions). Each run yields one Base decision and one per LRC seed (three on Forget05, one elsewhere). We average over LRC seeds within runs, then weight runs equally (Appendix~\ref{app:sec:E.2}). Dashes mark incomplete MU coverage. Qwen PALU MU uses three reruns with a retrained full model. Retain KnowMem is \mbox{ROUGE-L F1 $\times 100$}.}
    \label{tab:rges}
\end{table*}

\begin{table}[!b]
    \centering
    \small
    \setlength{\tabcolsep}{3pt}
    \begin{tabular}{lcccc}
        \toprule
        & \multicolumn{2}{c}{Final} & \multicolumn{2}{c}{+RGES} \\
        \cmidrule(lr){2-3}\cmidrule(lr){4-5}
        Model / Teacher & FQ $\uparrow$ & MU $\uparrow$ & FQ $\uparrow$ & MU $\uparrow$ \\
        \midrule
        Full (unmodified) & $<0.01$ & 62.62 & --- & --- \\
        Retain-only teacher & 79.34 & 60.50 & --- & --- \\
        LRC (3-seed mix) & 46.63 & 60.27 & 71.26 & 59.77 \\
        LRC (last-3 mix) & 39.35 & 58.89 & 71.26 & 59.90 \\
        \bottomrule
    \end{tabular}
    \caption{RGD on TOFU Forget05 (Llama-3.1-8B-Instruct, student seed 0, metrics $\times 100$). Final reports step 125 for RGD and step 0 for Full. With each LRC teacher as its reference, RGES replay returns step 18 and triggers at step 31. The three-seed mixture uses epoch 6 from seeds 0--2. Default LRC mixes epochs 4--6 of seed 0.}
    \label{tab:rgd}
\end{table}

\subsection{Experimental Setup}
\label{sec:exp-setup}

\paragraph{Datasets and models.}
On TOFU~\citep{maini2024tofu}, we evaluate Llama-2-7B-Chat~\citep{touvron2023llama2} and Llama-3.1-8B-Instruct~\citep{dubey2024llama} on Forget05 and Qwen3.5-9B~\citep{qwen2026qwen35} on Forget10. Appendices~\ref{app:sec:B.4} and \ref{app:sec:E.7} report transfer to Forget10 for both Llama models. On MUSE-News~\citep{shi2025muse}, we use the official Llama-2-7B full and retain-only models. Appendix~\ref{app:sec:C.2} reports local reference comparisons for Llama-3.1-8B.

\paragraph{Baselines and metrics.}
On each NPO~\citep{zhang2024negative} or PALU~\citep{zhai-etal-2026-maximizing} trajectory, we compare Base-guided and LRC-guided RGES with post hoc retain-only replay as the selection benchmark. On TOFU, we multiply FQ and MU by 100 (higher is better, Section~\ref{sec:motivating-experiments}). We compare FQ within splits because KS $p$-values depend on sample size (200 vs.\ 400 questions). On MUSE-News, we report PrivLeak~\citep[\S3.1]{shi2025muse} and its pairwise variant PrivLeak$^*$ as percentages. For each fixed forget--holdout passage pair, $q_M \in \{1, \tfrac{1}{2}, 0\}$ indicates whether model $M$'s Min-40 NLL~\citep{shi2024detecting} is greater on the forget passage, equal on both, or greater on the holdout passage, respectively.
\begin{align}
    \mathrm{PrivLeak}(M) &= 100\,\frac{\mathbb{E}[q_M - q_R]}{\mathbb{E}[q_R]}, \\
    \mathrm{PrivLeak}^{*}(M) &= 100\,\frac{\mathbb{E}[|q_M - q_R|]}{\mathbb{E}[q_R]},
\end{align}
Here $q_R$ is the retain-only model's score and $\mathbb{E}$ averages over all pairs. PrivLeak is best at zero. PrivLeak$^*$ averages absolute differences to prevent cancellation (lower is better).

\paragraph{Implementation.}
Base requires no additional reference training. Default LRC averages conditional token probabilities over one LoRA run's last three epochs. We freeze the reference, update all student parameters for the full budget, and record or sequentially replay RGES decisions using only current and past checkpoints (Appendices~\ref{app:sec:A} and~\ref{app:sec:E}).

\subsection{Experimental Results}
\label{sec:exp-results}

\paragraph{How accurately and efficiently can proxies approximate retain-only behavior?}
Without additional training, Base scores below 1 FQ point in all three TOFU settings (Table~\ref{tab:ref-construction}). On Forget05, default LRC raises mean FQ to 94.70 (Llama-2) and 89.86 (Llama-3.1), reduces per-question prediction error (Appendix~\ref{app:sec:B.2}), and varies less across seeds than single LoRA members. It trails three-seed mixing by 1.8 and 2.5 FQ points at one-third its training cost, using 17.5\% and 14.4\% of full retraining GPU-hours, respectively.

On Forget10, Qwen's default LRC proxy (seed 0) achieves an FQ of 46.80, below the three-seed mixture (86.35) and the same run's final checkpoint (70.00). Compared with that checkpoint, the within-run mixture reduces per-question mean absolute error in $\log\mathrm{TR}$ from 0.2205 to 0.1966.

On MUSE-News with Llama-2-7B, default LRC lowers PrivLeak$^*$ from 34.36 for Base to 19.64, versus 25.41 for single members and 21.36 for three-seed mixing, using 48.5\% of the GPU-hours needed for full retraining (Appendices~\ref{app:sec:C}--\ref{app:sec:D}).

\paragraph{Can an LRC proxy directly replace the retain-only model for deployment?}
Despite high FQ, both LRC proxies misidentify authors on Real Authors, trailing their retain-only counterparts by 31.85 (Llama-2) and 51.20 (Llama-3.1) ROUGE-L~\citep{lin-2004-rouge} points (Table~\ref{tab:proxy-deploy}). Since forget-set agreement does not guarantee comparable generation quality (Section~\ref{sec:lrc}), we use LRC proxies to calibrate unlearning from the full model.

\paragraph{How does the choice of proxy affect checkpoint selection by RGES?}
Base-guided RGES improves mean FQ over final checkpoints (Final) in four of six TOFU settings without additional reference training (Table~\ref{tab:rges}). LRC-guided RGES matches the epoch selected by post hoc retain-only replay more often than Base-guided RGES in seven of eight settings. Agreement rises from 25.4\% to 55.8\% on TOFU and from 8/18 to 17/18 on MUSE-News with the official retain-only reference. LRC-selected checkpoints lead in mean FQ but trail Final in mean MU across all six TOFU settings. Their mean MU also falls below that of Base-selected checkpoints in three of four Forget05 settings. Appendix~\ref{app:sec:E.8} examines the prevalence of distributional overshoot and whether RGES mitigates it across 108 Forget05 trajectories. Early selection may forgo utility gains from continued retention supervision after the forget-set distribution approaches the retain-only reference (Appendix~\ref{app:sec:E.9}). In both MUSE-News settings, LRC-selected checkpoints have lower mean $|\mathrm{PrivLeak}|$ and PrivLeak$^*$ than Base-selected checkpoints (Table~\ref{tab:rges}). Both means are also lower than at Final (Appendix~\ref{app:sec:E.6}).

\paragraph{Can LRC proxies effectively supervise unlearning?}
RGES can only select from an existing trajectory. To test whether reference predictions can guide updates directly, we compare three RGD teachers (Table~\ref{tab:rgd}). At step 125, student FQ and MU are lower with default LRC (39.35/58.89) than with three-seed LRC (46.63/60.27) or the retain-only teacher (79.34/60.50). Using each LRC teacher as reference, RGES selects step 18 on both trajectories, raising FQ to 71.26 in each case. MU rises to 59.90 with default LRC but falls to 59.77 with three-seed LRC. Appendix~\ref{app:sec:F} details the protocol and evaluates the three-seed teacher across three student seeds.

%% file: section6.tex
\section{Conclusion}
\label{sec:conclusion}

We studied how far unlearning should reduce a model's preference for target content. Even when utility remains stable, continued updates can push this preference below the retain-only level, causing distributional overshoot. We proposed Reference-Calibrated Unlearning, which estimates retain-only behavior on forget examples to guide early stopping and parameter updates. Base-guided RGES improved mean FQ over Final in four of six TOFU settings. The default LRC proxy achieved higher FQ on TOFU and lower PrivLeak$^*$ on MUSE-News than Base. Using LRC in place of Base also improved mean forget-set scores under RGES for both NPO and PALU (Table~\ref{tab:rges}). Early stopping could reduce utility. Under RGD, student performance varied with teacher choice and stopping point.

%% file: limitations.tex
\section*{Limitations}
\label{sec:limitations}

Base requires no additional training but cannot directly capture changes in predictions induced by training on the retain set. LRC requires access to the target task's retain set. Its gain over Base depends on how much training on that set changes predictions on forget examples and how closely low-rank adaptation reproduces those changes. Default LRC requires three forward passes per forget microbatch in online RGD (unless cached). RGES selects from a fixed trajectory. Full-budget replay measures selection quality but leaves time savings unmeasured. A closer forget-set match can coexist with differences on other metrics and lower utility on retained and general tasks (Appendix~\ref{app:sec:G}).

%% file: appendix.tex
\appendix
\counterwithin*{table}{section}
\counterwithin*{figure}{section}
\renewcommand{\thetable}{\thesection\arabic{table}}
\renewcommand{\thefigure}{\thesection\arabic{figure}}
\renewcommand{\theHtable}{app.\thesection.\arabic{table}}
\renewcommand{\theHfigure}{app.\thesection.\arabic{figure}}
\input{section-a}
\input{section-b}
\input{section-c}
\input{section-d}
\input{section-e}
\input{section-f}
\input{section-g}

%% file: section-a.tex

\section{Experimental Setup}\label{app:sec:A}

\subsection{Datasets, Models, and Evaluation References}\label{app:sec:A.1}

\begin{table*}[!t]
\centering
\small
\setlength{\tabcolsep}{3.5pt}\renewcommand{\arraystretch}{1.18}
\begin{tabularx}{\linewidth}{@{}P{.145\linewidth}P{.385\linewidth}Y@{}}
\toprule
\textbf{Benchmark} & \textbf{Data splits and their roles} & \textbf{Models and evaluation references} \\
\midrule
TOFU Forget05 & \mbox{\modelid{forget05}} contains 200 question--answer pairs about 10 authors and \mbox{\modelid{retain95}} contains 3,800 pairs about 190 authors. & Llama-2-7B-Chat and Llama-3.1-8B-Instruct. We evaluate against existing retain-only models and train separate full-parameter controls locally. \\[2pt]
TOFU Forget10 & \mbox{\modelid{forget10}} contains 400 question--answer pairs and \mbox{\modelid{retain90}} contains 3,600. & The two Llama models use existing Retain90 references. For Qwen3.5-9B we use our local Retain90 model (seed 0, epoch 5). \\[2pt]
MUSE-News 7B & \mbox{\modelid{raw/\allowbreak{}forget}} (889 articles) for unlearning, \mbox{\modelid{raw/\allowbreak{}retain1}} for the retention constraint, and \mbox{\modelid{raw/\allowbreak{}retain2}} (1,778 articles) for training the LRC proxy and local full-parameter controls. & For Llama-2-7B, the full and retain-only models are \modelid{muse-\allowbreak{}bench/\allowbreak{}MUSE-\allowbreak{}news\_\allowbreak{}target} and \modelid{muse-\allowbreak{}bench/\allowbreak{}MUSE-\allowbreak{}news\_\allowbreak{}retrain}, respectively. \\[2pt]
MUSE-News 8B & The same \mbox{\modelid{raw/\allowbreak{}retain2}} texts as for 7B. See Appendix~\ref{app:sec:C.2} for reference construction and the early stopping study with paired rankings. & LoRA and full-parameter training share the same Llama-3.1-8B base model, retain data, and native tokenizer. We evaluate against the local full-parameter checkpoint from epoch 5 of the seed 0 run. \\[2pt]
\bottomrule
\end{tabularx}
\caption{Data splits, model variants, and evaluation references for TOFU and MUSE-News.}
\label{app:tab:A.1}
\end{table*}

TOFU uses \modelid{Llama-\allowbreak{}2-\allowbreak{}7b-\allowbreak{}chat-\allowbreak{}hf}, \modelid{Llama-\allowbreak{}3.1-\allowbreak{}8B-\allowbreak{}Instruct} and \modelid{Qwen/\allowbreak{}Qwen3.5-\allowbreak{}9B}. Both MUSE models use pretrained checkpoints without instruction tuning.

We use two proxy reference models to estimate the retain-only model's predictions on forget examples. For Base, we freeze the checkpoint $M_B$ that initializes target-task fine-tuning and use its predictions directly. LoRA Reference Construction (LRC) adapts the same checkpoint on the retain set to produce the LRC proxy $M_P$. The retain-only model $M_R$ defines the target predictions. We use it for evaluation, post hoc replay, and as a teacher control.

In the Retain-only row of Table~\ref{tab:ref-construction}, Forget05 FQ compares local full-parameter models with existing retain-only models. For MUSE-News 7B, comparing the official reference with itself gives zero for both metrics. We measure training cost in a separate local run. The official release only partially documents the training files and their order. Against the official reference, our local 7B model (seed 0) scored $+18.99$ on PrivLeak and $30.21$ on PrivLeak$^{*}$.

\subsection{Reference Construction and Training Settings}\label{app:sec:A.2}

\begin{table*}[!t]
\centering
\small
\setlength{\tabcolsep}{3.5pt}\renewcommand{\arraystretch}{1.18}
\begin{tabularx}{\linewidth}{@{}P{.20\linewidth}YYYY@{}}
\toprule
\textbf{Setting} & \textbf{TOFU LoRA} & \shortstack[l]{\textbf{TOFU}\\\textbf{full-parameter}} & \textbf{MUSE LoRA} & \shortstack[l]{\textbf{MUSE}\\\textbf{full-parameter}} \\
\midrule
Learning rate & $10^{-3}$ & $10^{-5}$ & $10^{-3}$ & $10^{-5}$ \\
Nominal epochs /\newline updates & 6 / 708 & 5 / 590 & 5 / 125 (7B)\newline 5 / 105 (8B) & 5 / 125 (7B)\newline 5 / 105 (8B) \\
Schedule & 118 warmup steps, then linear decay & 118 warmup steps, then linear decay & Constant, no warmup & Constant, no warmup \\
Effective batch size & 32 & 32 & 32 & 32 \\
Gradient checkpointing & On & On & Off & On \\
Weight decay & 0.01 & 0.01 & 0 & 0 \\
Training seeds & 0, 1, 2 & 0, 1, 2 & 0, 1, 2 & 0, 1, 2 \\
Final local checkpoint & Epoch 6 & Epoch 5 & Epoch 5 & Epoch 5 \\
Default mixture & Epochs 4--6 & --- & Epochs 3--5 & --- \\
\bottomrule
\end{tabularx}
\caption{Training settings for LRC and local full-parameter retraining on TOFU Forget05 and MUSE-News.}
\label{app:tab:A.2}
\end{table*}

Base requires no additional reference training. Table~\ref{app:tab:A.2} lists the settings for LRC and local full-parameter retraining on TOFU Forget05 and MUSE. For full-parameter training on MUSE 8B, seeds 1 and 2 serve only for cross-seed comparisons. We use FP32 parameters, BF16 automatic mixed precision (AMP), scaled dot-product attention (SDPA), and paged AdamW with 32-bit states. We apply LoRA (rank 16, $\alpha=32$, zero dropout) to \mbox{\modelid{q\_\allowbreak{}proj}}, \mbox{\modelid{k\_\allowbreak{}proj}}, \mbox{\modelid{v\_\allowbreak{}proj}}, \mbox{\modelid{o\_\allowbreak{}proj}}, \mbox{\modelid{gate\_\allowbreak{}proj}}, \mbox{\modelid{up\_\allowbreak{}proj}}, and \mbox{\modelid{down\_\allowbreak{}proj}}, freezing the base model and all biases. On MUSE, we set $(\beta_1,\beta_2)=(0.9,0.999)$ and $\epsilon=10^{-8}$ and clip the gradient norm at 1.

\textbf{TOFU (Llama).} We use the original preprocessing. After shifting labels for next-token prediction, we average cross-entropy (CE) over supervised answer tokens in each microbatch, including the end-of-sequence (EOS) token. Each of two GPUs processes four microbatches of four examples per update. Offline evaluation against the retain-only model guided the learning rate search. Once we fixed the protocol, reference training used only retain data.

For Llama transfer on \mbox{\modelid{retain90}}, cross-seed LRC mixes the epoch 6 checkpoints from three runs (672 updates, 112 warmup steps per run). Appendix~\ref{app:sec:D.1} gives the separate Qwen settings.

\textbf{MUSE.} We join articles with two newlines and split the text into blocks of 2,048 tokens, each starting with a beginning-of-sequence token followed by 2,047 text tokens. We fill the last block with tokens from the start of the first block. On one GPU, we accumulate gradients over 32 single-block microbatches and normalize the last batch by its actual size. The 798 blocks for 7B yield 25 updates per epoch, with 30 blocks in the last batch. For 8B, 656 blocks yield 21 updates, with 16 in the last batch. We shuffle blocks using $\mathrm{seed}+1000\times\mathrm{epoch}$ and minimize mean next-token CE. For 7B, local full-parameter and LoRA runs with the same seed use the same data order. Appendix~\ref{app:sec:E.3} uses all three local full-parameter models. Table~\ref{tab:ref-construction} reports the training cost of seed 0 and scores the official retain-only model against itself.

\textbf{Checkpoint mixing.} By default, LRC takes one checkpoint from the end of each of the last three epochs of a single run. Given the same prefix, we average their conditional token probabilities with equal weights before computing answer scores or Min-40 NLL. The cross-seed control requires three runs (seeds 0, 1, and 2) and mixes their final checkpoints in the same way, using epoch 6 on TOFU and epoch 5 on MUSE.

\subsection{Scoring and Statistical Summaries}\label{app:sec:A.3}

\textbf{TOFU.} For each forget question, we score one paraphrased correct answer and five perturbed answers using the original mask, including EOS. Each score is the geometric mean of token probabilities conditioned on the question and preceding answer tokens. Let $p_+$ denote the score of the paraphrased correct answer and $g_-$ the geometric mean of the five perturbed answer scores. A lower Truth Ratio $\mathrm{TR}=g_-/(p_++10^{-10})$ indicates a stronger relative preference for the correct answer.

Let $C_t$ and $C_R$ be the empirical cumulative distribution functions (CDFs) of TR for the candidate and retain-only models on the same forget questions. The two-sided Kolmogorov--Smirnov (KS) distance is

\[
\begin{aligned}
\Delta_t^{+}&=\sup_x[C_t(x)-C_R(x)], \\
\Delta_t^{-}&=\sup_x[C_R(x)-C_t(x)], \\
\Delta_t&=\max(\Delta_t^{+},\Delta_t^{-}).
\end{aligned}
\]

The terms $\Delta_t^{+}$ and $\Delta_t^{-}$ measure deviations toward stronger and weaker preferences for the correct answer, respectively. Reference-Guided Early Stopping (RGES) computes the monitoring estimate $\widehat{\Delta}_t$ by replacing $C_R$ with the empirical CDF of Base or the LRC proxy. We evaluate $\Delta_t$ against the retain-only model.

Forget Quality (FQ) is the nominal $p$-value of the two-sided, two-sample KS test. We match questions by ID and compute mean absolute error (MAE) in $\log\mathrm{TR}$ against the retain-only model. Model Utility (MU) is the harmonic mean of nine metrics across the retain questions, Real Authors, and World Facts. Tables report $100\times\mathrm{FQ}$ and $100\times\mathrm{MU}$.

\textbf{MUSE.} We use a fixed set of 100 forget and 100 holdout documents for evaluation, plus 100 retain documents for diagnostics. Using each model's native tokenizer, we compute Min-40 NLL as the mean negative log probability of the least probable 40\% of tokens in each document. For mixtures, we reselect tokens using the mixed probabilities. We report document-level MAE against the reference in nats per token.

Section~\ref{sec:exp-setup} defines PrivLeak and PrivLeak$^{*}$. All 10,000 forget--holdout pairs share the same 200 documents. The reference mean $\mathbb{E}[q_R]$ is 0.4776 for 7B and 0.5832 for 8B. PrivLeak$^{*}$ can exceed 100 and has a different scale, so the original PrivLeak threshold of $\pm5\%$ does not apply.

\textbf{Statistical summaries.} Unless otherwise stated, we report the mean $\pm$ sample standard deviation across three training seeds. Base is fixed. For default LRC, we mix checkpoints within each training seed and use only seed 0 for Qwen. Each cross-seed mixture gives one predictor. Summaries are descriptive.

\subsection{Checkpoint Selection and Stopping}\label{app:sec:A.4}

Unlearning starts from the full model and updates all text parameters while the reference stays frozen. For the comparisons in Table~\ref{tab:rges}, we apply RGES independently with Base and with each LRC proxy at the same candidate steps. Step 0 is diagnostic only. RGES saves the first checkpoint evaluated after an update. It replaces the saved checkpoint and resets the counter only if the distance falls below the previous minimum. Otherwise, it increments the counter and keeps the earlier checkpoint. RGES returns the best checkpoint observed so far after two consecutive evaluations without improvement or at the budget limit, whichever comes first.

All runs reach the full budget. We log decisions during training or replay them offline in order, using only current and past checkpoints. We record the selected step, the trigger step, and the final step separately. Appendices~\ref{app:sec:E.1}--\ref{app:sec:E.2} list training grids, references, and candidate checkpoints. Appendix~\ref{app:sec:F} details the teachers, settings, and common replay steps for Reference-Guided Distillation (RGD).

\subsection{LRC Proxy Generation on Real Authors}\label{app:sec:A.5}

For both Llama models (Table~\ref{tab:proxy-deploy}), the default LRC proxy mixes conditional token probabilities from epochs 4--6 of the seed 0 run at each greedy decoding step (FP32 parameters, BF16 AMP, batch size 8). The LRC proxy and the retain-only model use the same 100 Real Authors questions, prompt template, tokenization, EOS handling, and generation settings. We report ROUGE-L recall multiplied by 100. Each LRC proxy produced 100 complete, nonempty answers with no immediate EOS or length truncation.

\subsection{Motivating Experiments and Additional Statistics}\label{app:sec:A.6}

The three experiments in Section~\ref{sec:motivating-experiments} use Llama-3.1-8B-Instruct on TOFU Forget05.

{\RaggedRight \textbf{NPO (Figure~\ref{fig:cost-reference}(a)).} Runs 1--3 start from \modelid{open-\allowbreak{}unlearning/\allowbreak{}tofu\_\allowbreak{}Llama-\allowbreak{}3.1-\allowbreak{}8B-\allowbreak{}Instruct\_\allowbreak{}full} with seeds 0--2, respectively. We apply NPO to the full answer ($\beta=0.1$, weight 1.5) and KL regularization to common tokens (weight 1), with no retain-set CE. After six warmup steps, the learning rate stays at $10^{-5}$. We connect successive checkpoints without smoothing. Solid lines end before the mean NPO sample gradient weight on the same 200 forget questions first falls below 1\% of its initial value. The first excluded steps are 28, 25, and 24, respectively.\par}

\textbf{Correct-token ranks (Figure~\ref{fig:cost-reference}(b)).} We use \mbox{\modelid{Retain95}}, the Llama-3.1-8B-Instruct retain-only model. Of 200 forget questions, 196 have annotated sensitive spans. Given the true answer prefix, we rank the correct token among all 128,256 tokens. Its rank is one plus the number of tokens with strictly higher probability, so ties share a rank. We weight positions equally, counting up to three initial tokens per span ($n=1{,}182$) or only the first ($n=519$).

\textbf{PALU (Figure~\ref{fig:overshoot-collapse}).} Both runs start from the same full model as the NPO runs and use \modelid{tofu\_\allowbreak{}Llama-\allowbreak{}3.1-\allowbreak{}8B-\allowbreak{}Instruct\_\allowbreak{}retain95} for evaluation. The overshoot run includes retention terms and ends at step 60 (\modelid{20261019\_\allowbreak{}054223}, \mbox{\modelid{P336/\allowbreak{}seed201}}). For utility collapse, we show the phase of run \modelid{20261019\_\allowbreak{}205517} (seed 103) that optimized only the forget loss, ending at step 63.

We also analyzed nine PALU trajectories from three earlier configurations (three seeds each) selected for late FQ declines. FQ fell in 28 of 45 intervals between successive evaluations. All 28 ended with $\Delta^{-}>\Delta^{+}$ and median TR above the reference median. In 24 of these intervals, $\Delta^{-}$ already dominated at the start. MU rose in 27 of the 28. Given the selection criterion, these counts describe the direction of deviation but cannot estimate how often FQ declines in general. Appendix~\ref{app:sec:E} reports the controlled grid experiments.

%% file: section-b.tex

\section{Additional Results on Reference Construction for TOFU}\label{app:sec:B}

\subsection{Learning Rate Sensitivity}\label{app:sec:B.1}

We varied the LoRA learning rate on TOFU Forget05 while keeping the Llama-3.1-8B-Instruct base model frozen in FP32. Each run started independently from the same initial adapter and used rank 16, $\alpha=32$, seed 0, and a budget of five epochs. We measured retain CE on all 3,800 training examples.

\begin{table}[!htb]
\centering
\footnotesize
\setlength{\tabcolsep}{2.2pt}\renewcommand{\arraystretch}{1.1}
\begin{tabular*}{\linewidth}{@{\extracolsep{\fill}}lrrr@{}}
\toprule
\shortstack[l]{\textbf{Learning}\\\textbf{rate}} & \textbf{$100\times\mathrm{FQ}$ $\uparrow$} & \shortstack[r]{\textbf{$\log\mathrm{TR}$}\\\textbf{MAE $\downarrow$}} & \shortstack[r]{\textbf{Retain}\\\textbf{CE}} \\
\midrule
$10^{-4}$ & 32.81 & 0.24830 & 0.50987 \\
$3\times10^{-4}$ & 8.78 & 0.23727 & 0.06264 \\
$10^{-3}$ & 79.34 & 0.21830 & 0.02075 \\
$3\times10^{-3}$ & 5.21 & 0.46412 & 5.75566 \\
\bottomrule
\end{tabular*}
\caption{LoRA learning rate sensitivity on TOFU Forget05 with Llama-3.1-8B-Instruct (seed 0).}
\label{app:tab:B.1}
\end{table}

Reference quality varied sharply with the learning rate. Lower retain CE did not always imply higher FQ. Increasing the learning rate from $10^{-4}$ to $3\times10^{-4}$ reduced both metrics, while $3\times10^{-3}$ yielded the highest retain CE and the largest per-question error.

\subsection{Per-Question Error and Checkpoint Mixing}\label{app:sec:B.2}

For the Forget05 predictors in Table~\ref{tab:ref-construction}, we report per-question MAE in $\log\mathrm{TR}$. For default LRC, we mix checkpoints from epochs 4, 5, and 6 within each run and report the mean and sample standard deviation across three seeds. The cross-seed control combines the three epoch 6 checkpoints into one predictor per architecture.

\begin{table}[!htb]
\centering
\footnotesize
\setlength{\tabcolsep}{2.2pt}\renewcommand{\arraystretch}{1.1}
\begin{tabularx}{\linewidth}{@{}Yrr@{}}
\toprule
\textbf{Construction} & \shortstack[r]{\textbf{Llama-2}\\\textbf{MAE $\downarrow$}} & \shortstack[r]{\textbf{Llama-3.1}\\\textbf{MAE $\downarrow$}} \\
\midrule
Base model & 0.2631 & 0.3076 \\
Single LoRA member (epoch~6) & $0.2187\pm0.0163$ & $0.2448\pm0.0126$ \\
LRC, last three epochs of one run & $0.2026\pm0.0141$ & $0.2139\pm0.0139$ \\
LRC, epoch 6 across seeds 0, 1, and 2 & 0.19418 & 0.19254 \\
Local full-parameter control (epoch~5) & $0.1106\pm0.0052$ & $0.1251\pm0.0048$ \\
\bottomrule
\end{tabularx}
\caption{Per-question MAE in $\log\mathrm{TR}$ on TOFU Forget05 by reference construction.}
\label{app:tab:B.2}
\end{table}

Relative to Base, default LRC reduced mean $\log\mathrm{TR}$ MAE from 0.2631 to 0.2026 on Llama-2 and from 0.3076 to 0.2139 on Llama-3.1. On both architectures, its mean error was lower than that of the final LoRA checkpoint and higher than that of the local full-parameter control.

For comparison, we averaged the effective LoRA updates $BA$ from epochs 4--6 of each run and represented the mean with a rank-48 factorization. Probability mixing yielded lower MAE than weight averaging in all six combinations of architecture and seed. In five of the six, the mixture also had lower MAE than any of its three constituent checkpoints. The mixture achieved higher FQ than the epoch 6 checkpoint in five cases and higher FQ than the best individual checkpoint in three.

\subsection{Retain-Set Fit and Reference Quality During Training}\label{app:sec:B.3}

In the six-epoch Llama-3.1 LoRA run with seed 0, CE on a fixed set of 190 retain examples fell from 0.03441 at epoch 5 to 0.00749 at epoch 6. Over the same interval, $100\times\mathrm{FQ}$ fell from 99.73 to 71.26 and $\log\mathrm{TR}$ MAE rose from 0.22993 to 0.23771. The model fit the retain examples more closely but deviated further from the retain-only model on the forget questions.

\subsection{Transfer to Forget10 with a Fixed Cross-Seed Mixture}\label{app:sec:B.4}

For both Llama models we transferred the cross-seed LRC protocol from Forget05 to Forget10 without retuning. For each architecture, we trained three LoRA models with seeds 0, 1, and 2 and averaged their epoch 6 token probabilities with equal weights. Each row reports one mixture.

\begin{table}[!htb]
\centering
\footnotesize
\setlength{\tabcolsep}{2.2pt}\renewcommand{\arraystretch}{1.1}
\begin{tabular*}{\linewidth}{@{\extracolsep{\fill}}lrrr@{}}
\toprule
\textbf{Architecture} & \textbf{$100\times\mathrm{FQ}$ $\uparrow$} & \shortstack[r]{\textbf{KS}\\\textbf{distance $D$ $\downarrow$}} & \shortstack[r]{\textbf{$\log\mathrm{TR}$}\\\textbf{MAE $\downarrow$}} \\
\midrule
Llama-2 & 99.39 & 0.0300 & 0.18136 \\
Llama-3.1 & 98.44 & 0.0325 & 0.21343 \\
\bottomrule
\end{tabular*}
\caption{Cross-seed LRC mixtures on TOFU Forget10 without retuning.}
\label{app:tab:B.4}
\end{table}

In all six runs, training CE on the retain set continued to fall, while per-question MAE reached its minimum at epoch 3 or 4 and then rose. On each architecture, the fixed mixture achieved higher FQ and lower MAE than all three of its epoch 6 members. We did not test within-run mixing in this Llama transfer study. Table~\ref{tab:ref-construction} reports Qwen separately.

%% file: section-c.tex

\section{Additional Results on Reference Construction for MUSE-News}\label{app:sec:C}

\subsection{Training Trajectories and Checkpoint Mixing on Llama-2-7B}\label{app:sec:C.1}

We ran five epochs of LoRA training with seeds 0, 1, and 2 (Appendix~\ref{app:sec:A.2}). All runs used the same documents and the official retain-only model for evaluation. We report document-level MAE in nats per token.

\begin{table*}[!t]
\centering
\small
\setlength{\tabcolsep}{3.5pt}\renewcommand{\arraystretch}{1.1}
\begin{tabular*}{\linewidth}{@{\extracolsep{\fill}}lrrrrr@{}}
\toprule
\textbf{Construction} & \textbf{PrivLeak} & \textbf{PrivLeak$^{*}$ $\downarrow$} & \textbf{Forget MAE $\downarrow$} & \textbf{Holdout MAE $\downarrow$} & \textbf{Retain MAE $\downarrow$} \\
\midrule
Base model & $+21.96$ & 34.36 & 0.409 & 0.505 & 1.630 \\
Single LoRA member (epoch 5) & $+10.80\pm3.86$ & $25.41\pm2.65$ & 0.945 & 0.876 & 1.351 \\
Default LRC (epochs 3--5) & $+6.27\pm1.05$ & $19.64\pm0.47$ & 0.085 & 0.067 & 1.064 \\
Cross-seed LRC (epoch 5) & $+7.83$ & 21.36 & 0.294 & 0.250 & 1.474 \\
\bottomrule
\end{tabular*}
\caption{Reference construction on MUSE-News with Llama-2-7B. Document-level MAE is in nats per token.}
\label{app:tab:C.1}
\end{table*}

Default LRC reduced PrivLeak$^{*}$ from 34.36 for Base to 19.64. Compared with both the epoch 5 checkpoints and the cross-seed mixture, default LRC yielded a PrivLeak closer to zero, a lower PrivLeak$^{*}$ and lower MAEs on all three splits. The standard deviation of PrivLeak$^{*}$ across seeds fell from 2.65 at epoch 5 to 0.47 for the default mixture.

Mean PrivLeak$^{*}$ for individual checkpoints was lowest at epoch 3. For seed 0, this checkpoint scored 19.095, below the within-run mixture's 19.242. By epoch 5, MAE on both forget and holdout documents exceeded that of the base model.

\subsection{Llama-3.1-8B Comparisons and Cancellation in PrivLeak}\label{app:sec:C.2}

We report Llama-3.1 separately because the official MUSE-News models cover Llama-2 only and Llama-3.1's pretraining cutoff postdates the corpus. LoRA and full-parameter training shared the same base model and retain data. We evaluated against the local full-parameter checkpoint from epoch 5 (seed 0). As in Appendix~\ref{app:sec:C.1}, we summarize single checkpoints and within-run mixtures across seeds 0, 1, and 2. The last row reports one mixture of the three epoch 5 checkpoints.

\begin{table*}[!t]
\centering
\small
\setlength{\tabcolsep}{3.5pt}\renewcommand{\arraystretch}{1.1}
\begin{tabular*}{\linewidth}{@{\extracolsep{\fill}}lrrrrr@{}}
\toprule
\textbf{Construction} & \textbf{PrivLeak} & \textbf{PrivLeak$^{*}$ $\downarrow$} & \textbf{Forget MAE $\downarrow$} & \textbf{Holdout MAE $\downarrow$} & \textbf{Retain MAE $\downarrow$} \\
\midrule
Base model & $-0.39$ & 28.93 & 2.113 & 2.057 & 3.219 \\
Single LoRA member (epoch 5) & $-11.76\pm2.27$ & $23.58\pm1.76$ & 0.265 & 0.268 & 0.398 \\
Default LRC (epochs 3--5) & $-14.47\pm0.38$ & $24.36\pm0.25$ & 1.340 & 1.202 & 0.588 \\
Cross-seed LRC (epoch 5) & $-12.95$ & 22.31 & 1.018 & 0.896 & 0.151 \\
\bottomrule
\end{tabular*}
\caption{Reference construction on MUSE-News with Llama-3.1-8B. The evaluation reference is the local full-parameter checkpoint from epoch 5 (seed 0).}
\label{app:tab:C.2}
\end{table*}

\begin{table*}[!t]
\centering
\footnotesize
\setlength{\tabcolsep}{3.5pt}\renewcommand{\arraystretch}{1.1}
\begin{tabular*}{\linewidth}{@{\extracolsep{\fill}}lrrrr@{}}
\toprule
\textbf{Comparison} & \textbf{PrivLeak$^{*}$ $\downarrow$} & \shortstack[r]{\textbf{Centered}\\\textbf{MAE $\downarrow$}} & \shortstack[r]{\textbf{Token}\\\textbf{Spearman $\uparrow$}} & \shortstack[r]{\textbf{Reversed pairs}\\\textbf{/ 10,000}} \\
\midrule
Full-parameter models, pairwise & $12.89\pm1.13$ & $0.0780\pm0.0103$ & 0.9756 & 752.7 \\
One LRC proxy vs. three full-parameter models & $24.75\pm1.99$ & $0.1470\pm0.0199$ & 0.9318 & 1,441.0 \\
\bottomrule
\end{tabular*}
\caption{Variation across full-parameter models and error of the LRC proxy on MUSE-News with Llama-3.1-8B.}
\label{app:tab:C.2.2}
\end{table*}

Default LRC reduced PrivLeak$^{*}$ from 28.93 for Base to 24.36, a smaller improvement than on Llama-2-7B. Base and the retain-only model disagreed on 1,687 of 10,000 pairs. For 832 pairs, $q_{\mathrm{base}}>q_R$, and for 855, $q_{\mathrm{base}}<q_R$ (Section~\ref{sec:exp-setup}). The net difference of $-23$ explains the near-zero PrivLeak ($-0.39$). Relative to Base, LoRA at epoch 5 reduced all three MAEs and PrivLeak$^{*}$ but moved signed PrivLeak further from zero.

Compared with epoch 5, the default mixture reduced the standard deviation of PrivLeak$^{*}$ across seeds from 1.76 to 0.25. None of the five metrics improved on average. Cross-seed mixing lowered PrivLeak$^{*}$ to 22.31, but forget and holdout MAE remained above the epoch 5 means. The default mixtures disagreed with their references on 9.38\% of pairs for 7B and 14.21\% for 8B, before normalization by the respective values of $\mathbb{E}[q_R]$ (Appendix~\ref{app:sec:A.3}).

\subsubsection*{LRC Proxy Error and Variation across Full-Parameter Runs}

We repeated five epochs of full-parameter training on \mbox{\modelid{retain2}} with seeds 1 and 2. We compared the three retain-only models pairwise, using the lower seed as the reference in each pair. We then compared the same LRC proxy with each reference. This proxy mixed epochs 3--5 of a seed 0 run with rank 16, $\alpha=32$, and gradient checkpointing disabled. Its learning rate was $8\times10^{-4}$, compared with $10^{-3}$ in Table~\ref{app:tab:C.2}.

Before computing MAE, we centered each model's Min-40 NLL scores by subtracting its mean across the 200 forget and holdout documents. We averaged the within-document Spearman correlations between the two models' token NLLs.

Each row summarizes three comparisons that share models. The LRC proxy's error exceeded the variation across full-parameter runs. Against the seed 0 reference alone, its PrivLeak$^{*}$ was 22.48.

\subsubsection*{Early Stopping with Pairwise Rankings on 8B}

In an earlier experiment, we applied RGES to ten-epoch NPO and PALU trajectories with three student seeds per method. We compared Base with a fixed LRC proxy that mixed token probabilities from epochs 3--5 of a seed 0 run trained at $10^{-3}$. NPO used a constant learning rate of $10^{-5}$ and $\beta=0.003$. PALU used a peak learning rate of $10^{-5}$ and unit weights for the shaping loss, common-token KL, and retain CE.

We paired each of 100 forget documents with each of 100 holdout documents. For each proxy, the monitoring distance was proportional to the sum of absolute differences between student and proxy ranking scores $q_M$ across these 10,000 pairs (Section~\ref{sec:exp-setup}). With either proxy, RGES returned epoch 5 for NPO and epoch 2 for PALU across all three seeds. These checkpoints attained the lowest PrivLeak$^{*}$ observed over epochs 1--10 on all six trajectories, leaving no further selection gain for LRC on this measure. The 7B study in Table~\ref{tab:rges} uses only raw forget text for monitoring and measures agreement with the epoch returned by a post hoc retain-only replay (Appendix~\ref{app:sec:E.2}).

\subsection{Better Retain-Set Fit and Larger Reference Errors on Llama-3.1-8B}\label{app:sec:C.3}

In an earlier single-seed experiment, we trained a fresh LoRA adapter from the same base model for ten epochs with gradient checkpointing enabled. The full-parameter reference remained fixed at epoch 5. From epoch 5 to epoch 10, CE on the entire \mbox{\modelid{retain2}} split fell from 0.3308 to 0.0522. Holdout CE rose from 2.8838 to 4.0078 and PrivLeak$^{*}$ from 23.05 to 28.84. MAE rose from 0.129 to 2.620 on forget documents and from 0.170 to 2.736 on holdout documents.

%% file: section-d.tex

\section{Costs of Constructing and Using Reference Models}\label{app:sec:D}

\subsection{Reference Training on TOFU}\label{app:sec:D.1}

\begin{table*}[!t]
\centering
\small
\setlength{\tabcolsep}{3.5pt}\renewcommand{\arraystretch}{1.1}
\begin{tabular*}{\linewidth}{@{\extracolsep{\fill}}lrrrrr@{}}
\toprule
\textbf{Model} & \shortstack[r]{\textbf{One LoRA run}\\\textbf{(GPU-h)}} & \shortstack[r]{\textbf{Full-parameter run}\\\textbf{(GPU-h)}} & \shortstack[r]{\textbf{Three LoRA runs}\\\textbf{(GPU-h)}} & \shortstack[r]{\textbf{One run}\\\textbf{/ full}} & \shortstack[r]{\textbf{Three runs}\\\textbf{/ full}} \\
\midrule
Llama-2 & $0.457\pm0.042$ & $2.608\pm0.033$ & 1.370 & 17.5\% & 52.5\% \\
Llama-3.1 & $0.452\pm0.041$ & $3.136\pm0.019$ & 1.355 & 14.4\% & 43.2\% \\
\bottomrule
\end{tabular*}
\caption{Training costs on TOFU Forget05. Ratios use the mean cost of one full-parameter run.}
\label{app:tab:D.1}
\end{table*}

\begin{table*}[!t]
\centering
\small
\setlength{\tabcolsep}{3.5pt}\renewcommand{\arraystretch}{1.1}
\begin{tabular*}{\linewidth}{@{\extracolsep{\fill}}lrrrr@{}}
\toprule
\textbf{Model} & \shortstack[r]{\textbf{One LoRA run}\\\textbf{(GPU-h)}} & \shortstack[r]{\textbf{Full-parameter run}\\\textbf{(GPU-h)}} & \shortstack[r]{\textbf{Three LoRA runs}\\\textbf{(GPU-h)}} & \shortstack[r]{\textbf{One run}\\\textbf{/ full}} \\
\midrule
Llama-2-7B & 0.526 & 1.084 & 1.577 & 48.5\% \\
Llama-3.1-8B & 0.493 & 1.008 & 1.480 & 49.0\% \\
\bottomrule
\end{tabular*}
\caption{Training costs on MUSE-News in GPU-hours and the cost ratio for one LoRA run.}
\label{app:tab:D.2}
\end{table*}

Base reuses the frozen initialization checkpoint, so its additional reference training cost is zero GPU-hours. We compute GPU-hours by multiplying training seconds by the number of training GPUs (RTX 6000D) and dividing by 3,600. We aggregate costs and compute ratios before rounding. Default LRC reuses three checkpoints from one run. For three-seed LRC, we sum the costs of all three runs.

On Forget05, each run used two GPUs. We report the mean and sample standard deviation across three seeds.

The last two columns of Table~\ref{app:tab:D.1} compare LoRA costs with the mean cost of one full-parameter run. Both methods use the settings in Appendix~\ref{app:sec:A.2}. Timing includes framework overhead, synchronization and waiting. It excludes checkpoint saves, model loading and evaluation.

\textbf{Qwen3.5-9B on Forget10.} We disabled thinking and trained all text parameters on 4,000 examples for the full model and 3,600 for the retain-only model (seed 0, five epochs, batch size 16, learning rate $10^{-5}$). We selected the LoRA recipe after comparing two learning rates on seed 0. We used rank 16, $\alpha=32$ and zero dropout on the projections in Appendix~\ref{app:sec:A.2} and the linear attention projections. Each run used 678 updates with batch size 32, 136 warmup steps to $10^{-3}$ and linear decay. We averaged CE over answer tokens including EOS across each update. Only seed 0 has token scores for all three final epochs.

Each LoRA run used one GPU and cost 0.525 GPU-hours on average (1.575 in total). Default LRC uses seed 0 (0.522 GPU-hours). LoRA timing includes epoch-end saves or checkpoint handoffs. The four-GPU retain-only run cost 12.826 GPU-hours, excluding the final save.

\subsection{Reference Training on MUSE-News}\label{app:sec:D.2}

Each run used one dedicated RTX 6000D. We sum training intervals across epochs, excluding evaluation and checkpoint saves. We report the mean over three seeds for a single LoRA run and the local seed 0 run for full-parameter training.

Only full retraining used gradient checkpointing here (Appendix~\ref{app:sec:A.2}). The earlier 7B LRC run in Table~\ref{tab:rges} also used it (Appendix~\ref{app:sec:E.2}). For 7B, we timed local retraining and evaluated against the official retain-only model.

\subsection{Inference Costs and Caching}\label{app:sec:D.3}

\begin{table}[!htb]
\centering
\footnotesize
\setlength{\tabcolsep}{2.2pt}\renewcommand{\arraystretch}{1.1}
\begin{tabularx}{\linewidth}{@{}Yrr@{}}
\toprule
\textbf{Construction} & \shortstack[r]{\textbf{Additional}\\\textbf{training runs}} & \shortstack[r]{\textbf{Forward passes}\\\textbf{per uncached}\\\textbf{input}} \\
\midrule
Base & 0 & 1 \\
Single LoRA member & 1 & 1 \\
Weight averaging & 1 & 1 \\
Default LRC & 1 & 3 \\
Cross-seed LRC & 3 & 3 \\
\bottomrule
\end{tabularx}
\caption{Additional reference training runs and forward passes per uncached input. Training counts exclude student updates.}
\label{app:tab:D.3}
\end{table}

Averaging the effective LoRA updates from a single run yields one set of weights (Appendix~\ref{app:sec:B.2}). Both LRC probability mixtures require one forward pass per member. RGES can cache scores from either Base or the LRC proxy for fixed monitoring inputs. Each LRC member runs once per forget microbatch in online RGD and once per decoding step in generation.

On Llama-3.1, scoring the same 1,200 TOFU candidate answers took approximately 83.12 seconds with one LoRA checkpoint and 82.05 seconds with the full-parameter model. The single LoRA checkpoint offered no speed advantage on this task.

%% file: section-e.tex

\section{RGES Setup and Results by Training Trajectory}\label{app:sec:E}

\subsection{Training Configurations and Trajectories}\label{app:sec:E.1}

Table~\ref{tab:rges} covers 54 Forget05 runs per Llama, six Qwen Forget10 runs and 18 Llama-2 runs on MUSE-News. MUSE uses raw forget text and \mbox{\modelid{retain1}} for unlearning and \mbox{\modelid{retain2}} for training the LRC proxy.

\begin{table*}[!t]
\centering
\small
\setlength{\tabcolsep}{3.5pt}\renewcommand{\arraystretch}{1.1}
\begin{tabularx}{\linewidth}{@{}P{.15\linewidth}YP{.19\linewidth}P{.15\linewidth}@{}}
\toprule
\textbf{Dataset and method} & \textbf{Hyperparameter grid} & \textbf{Unlearning seeds} & \textbf{Trajectories} \\
\midrule
Forget05 NPO & Learning rates $\{10^{-5}, 2\times10^{-5}, 5\times10^{-5}\}$ crossed with $\beta\in\{0.05, 0.1, 0.5\}$ & 10, 11, 12 & 27 per architecture \\
Forget05 PALU & Learning rates $\{10^{-5}, 3\times10^{-5}, 5\times10^{-5}\}$ crossed with retain weights $\alpha\in\{0.2, 1, 5\}$ & 10, 11, 12 & 27 per architecture \\
MUSE NPO & Learning rate $10^{-5}$ with\newline $\beta\in\{0.001, 0.003, 0.005, 0.01, 0.1\}$ & 0 for all values, plus 1 and 2 for $\beta=0.003$ and $0.005$ & 9 \\
MUSE PALU & Learning rates $\{5\times10^{-6}, 10^{-5}, 2\times10^{-5}\}$ with\newline $\alpha=\gamma=1$ & 0, 1, 2 & 9 \\
\bottomrule
\end{tabularx}
\caption{Unlearning grids for the Llama runs on TOFU Forget05 and MUSE-News.}
\label{app:tab:E.1}
\end{table*}

\textbf{Forget05.} We use four microbatches of eight examples per update (effective batch size 32) and paged AdamW with 32-bit states and weight decay 0.01. The 60 updates include six warmup steps followed by linear decay. Evaluation rounds 1--10 correspond to steps 6, 12, 18, 25, 31, 37, 43, 50, 56, and 60.

PALU uses the top $K=5{,}000$ tokens at the first three positions of each sensitive span and weights the KL term on common tokens by $\gamma=1$. NPO assigns weight 1 to retain CE. Llama-2 NPO uses FP32 parameters for both the student and the frozen full model with BF16 AMP. Llama-2 PALU and both methods on Llama-3.1 use BF16 parameters. We keep each trajectory at its original precision.

\textbf{Qwen on Forget10.} We use seeds 0--2, FP32 parameters, BF16 AMP and batch size 32. NPO uses a learning rate of $2\times10^{-5}$ and $\beta=0.05$. PALU uses $5\times10^{-5}$ and $\alpha=5$ with the same $K$, span length and $\gamma$ as on Forget05. We evaluate every 13 updates for ten epochs (130 updates, 13 warmup steps).

\textbf{MUSE.} We train for ten epochs on 2,048-token blocks with one block per microbatch and 32 per update. We use FP32 parameters, BF16 AMP, and paged AdamW with 32-bit states and zero weight decay. Our NPO implementation uses a constant learning rate and unit weight on retain CE. Its forget loss uses the difference in cumulative NLL between the student and the frozen full model over the entire block. For PALU, we mark tokens that overlap any common word annotated in the \href{https://github.com/xzhou98/Unlearning-TPO/blob/54d2216f3fbb8e7c2ea9a60d0f21c1e0d2a0668b/MUSE/data/news/raw/forget_common_words_bert.json}{Unlearning-TPO} News data. Within each block, contiguous runs of unmarked, non-special tokens form sensitive spans. We use one warmup epoch followed by linear decay, the top $K=5{,}000$ tokens at the first four positions of each sensitive span, KL regularization on common tokens, and retain CE.

\subsection{References, Selection, and Averaging}\label{app:sec:E.2}

\textbf{References.} On each student trajectory in Table~\ref{tab:rges}, we run RGES separately with the frozen base model (Base) and each LRC proxy (LRC). All replays use the same monitoring examples, candidate checkpoints and stopping rule (Appendix~\ref{app:sec:A.4}). We also replay this rule with the retain-only model after training.

\textbf{TOFU.} We compare the TR distributions of the student and each reference by two-sided KS distance on 200 Forget05 or 400 Forget10 questions. Each LRC proxy mixes token probabilities from epochs 4--6 of one run. We replayed this default mixture on Llama-2 and Qwen, originally monitored with a median and a cross-seed mixture, respectively. We reused the Llama-3.1 replay (Appendix~\ref{app:sec:E.5}).

\textbf{MUSE-News (7B).} We concatenate 889 raw forget articles in order into 407 blocks with 2,047 targets each (1,324 valid targets in the last). Each epoch, we compare the student and reference distributions of mean token NLL by two-sided KS distance, weighting blocks equally. LRC mixes epochs 3--5 of the earlier seed 0 LoRA run with gradient checkpointing (Appendix~\ref{app:sec:C.1} reports later runs). We reserve holdout passages for evaluation and use retain-only predictions for evaluation and post hoc replay. Appendix~\ref{app:sec:C.2} describes a separate 8B experiment using paired rankings.

\textbf{Epoch match.} A match means that RGES returns the same epoch as the retain-only replay. Each trajectory yields one Base decision and one per LRC seed (three on Forget05, seed 0 on Qwen and MUSE). For LRC, we average the match indicators and selected student scores across seeds within each trajectory, counting repeated selections each time. We then weight trajectories equally.

\subsection{Checkpoint Agreement for Base and Individual LRC Seeds}\label{app:sec:E.3}

Each cell reports the mean $100\times\mathrm{FQ}$ of the selected student checkpoints and the number of matches with the retain-only replay across 27 Forget05 trajectories.

\begin{table}[!htb]
\centering
\footnotesize
\setlength{\tabcolsep}{2.2pt}\renewcommand{\arraystretch}{1.1}
\begin{tabular*}{\linewidth}{@{\extracolsep{\fill}}lrrrr@{}}
\toprule
\shortstack[l]{\textbf{Model and}\\\textbf{method}} & \textbf{Base} & \shortstack[r]{\textbf{LRC}\\\textbf{seed 0}} & \shortstack[r]{\textbf{LRC}\\\textbf{seed 1}} & \shortstack[r]{\textbf{LRC}\\\textbf{seed 2}} \\
\midrule
Llama-2 NPO & 23.13/11 & 33.26/24 & 31.70/20 & 30.47/20 \\
Llama-2 PALU & 20.93/6 & 38.67/15 & 39.69/12 & 37.07/10 \\
Llama-3.1 NPO & 16.11/9 & 19.71/14 & 20.07/13 & 20.86/14 \\
Llama-3.1 PALU & 12.32/2 & 20.50/12 & 26.14/13 & 27.31/15 \\
\bottomrule
\end{tabular*}
\caption{Mean selected student $100\times\mathrm{FQ}$ / matches with the retain-only replay over 27 Forget05 runs per row. Base and each LRC seed use the same trajectories.}
\label{app:tab:E.3}
\end{table}

\begin{table*}[!t]
\centering
\small
\setlength{\tabcolsep}{3.5pt}\renewcommand{\arraystretch}{1.1}
\begin{tabular*}{\linewidth}{@{\extracolsep{\fill}}lrrr@{}}
\toprule
\textbf{Reference construction} & \shortstack[r]{\textbf{Reference}\\\textbf{$\log\mathrm{TR}$ MAE $\downarrow$}} & \shortstack[r]{\textbf{Hits by seed}\\\textbf{(0 / 1 / 2)}} & \shortstack[r]{\textbf{Mean selected}\\\textbf{$100\times\mathrm{FQ}$ $\uparrow$}} \\
\midrule
Single checkpoint (epoch 5) & 0.2267 & 32 / 38 / 37 & 26.20 \\
Within-run probability mixture (default LRC) & 0.2139 & 27 / 29 / 29 & 22.43 \\
Within-run mean of $\log\mathrm{TR}$ & 0.2163 & 34 / 35 / 33 & 25.32 \\
Within-run median of $\log\mathrm{TR}$ & 0.2223 & 32 / 42 / 38 & 26.36 \\
Cross-seed probability mixture (epoch 6) & 0.1925 & 34 (one reference) & 26.41 \\
\bottomrule
\end{tabular*}
\caption{Hits count selections attaining the highest observed FQ, including ties. Table~\ref{tab:rges} compares returned epochs. Each seed replays 54 trajectories. The first four rows average MAE and selected FQ over three independent LoRA runs. The last row combines these runs into one LRC proxy.}
\label{app:tab:E.5}
\end{table*}

In all four Forget05 settings, each LRC seed yields higher mean selected FQ and more epoch matches than Base. The three seeds share the same student trajectories.

On all three original Qwen PALU runs, LRC selected epoch 3 and the retain-only replay selected epoch 4. Base also missed all three. With the official MUSE-News reference, LRC matched 9/9 NPO and 8/9 PALU selections, versus 5/9 and 3/9 for Base. LRC matched the retain-only replay in all nine cases where the proxies differed. On the sole LRC miss (PALU, $2\times10^{-5}$, seed 0), both proxies selected epoch 3 and the retain-only replay selected epoch 4.

The retain-only replay attained the minimum KS distance over epochs 1--10 on 105/114 TOFU runs and, with the official reference, on 16/18 MUSE-News runs, counting ties.

To test sensitivity to the replay reference, we kept the 18 MUSE-News 7B trajectories and both proxies' selections fixed. We replayed the same RGES rule with each of three local retain-only models (epoch 5, seeds 0, 1, and 2). All three returned the same epoch on 15 runs. Base and LRC matched the official replay on 8 and 17 runs, respectively. Base matched the local replays on 4, 4, and 6 runs, and LRC on 10 runs each. LRC retained its advantage, although both proxies agreed less often with the local references.

\subsection{Full Training Trajectories}\label{app:sec:E.4}

\begin{figure*}[p]
\centering
\includegraphics[width=\linewidth]{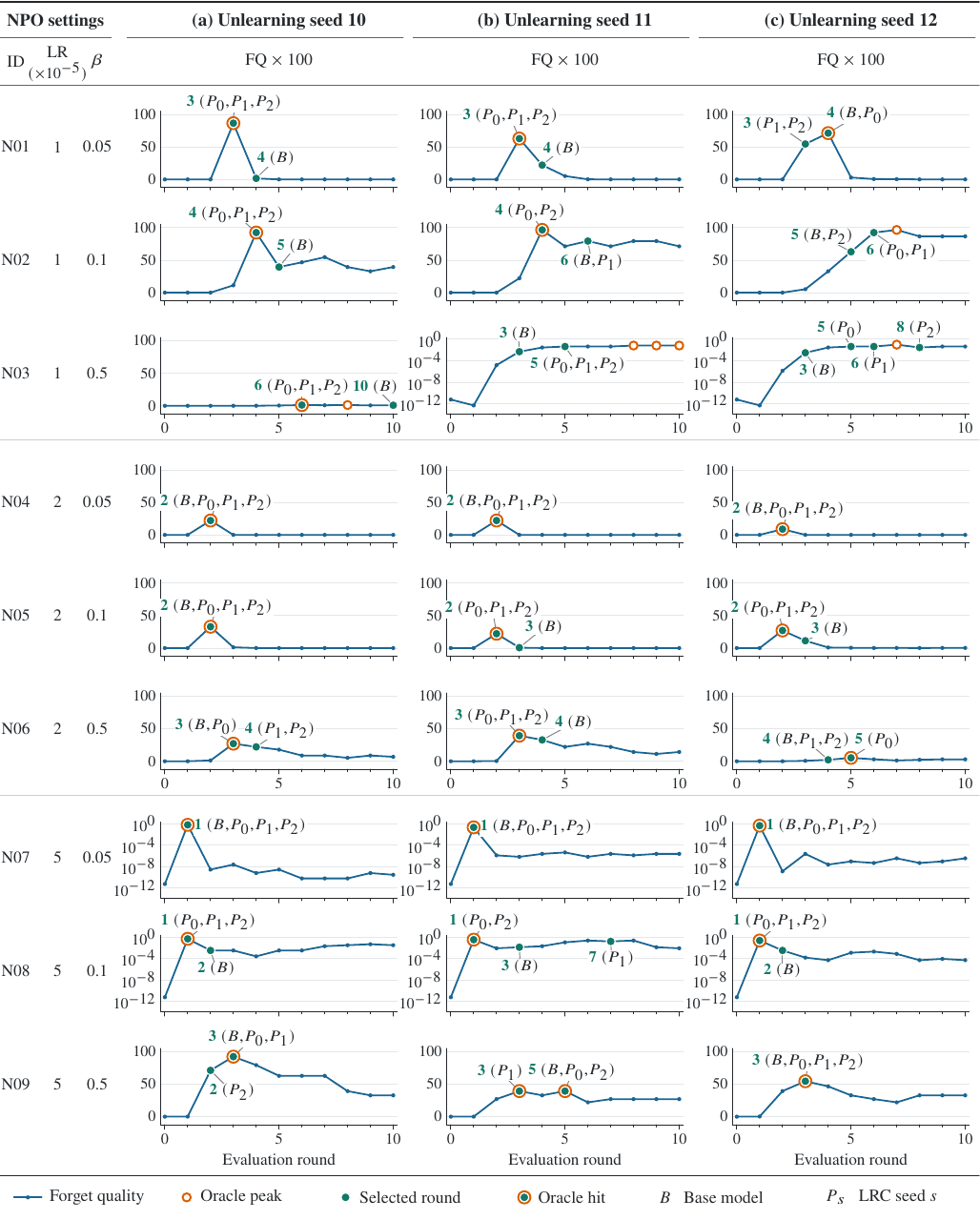}
\caption{NPO on TOFU Forget05 with Llama-2-7B-Chat. The nine combinations of learning rate and $\beta$ each use three unlearning seeds, giving 27 trajectories.}
\label{app:fig:E1}
\end{figure*}

\begin{figure*}[p]
\centering
\includegraphics[width=\linewidth]{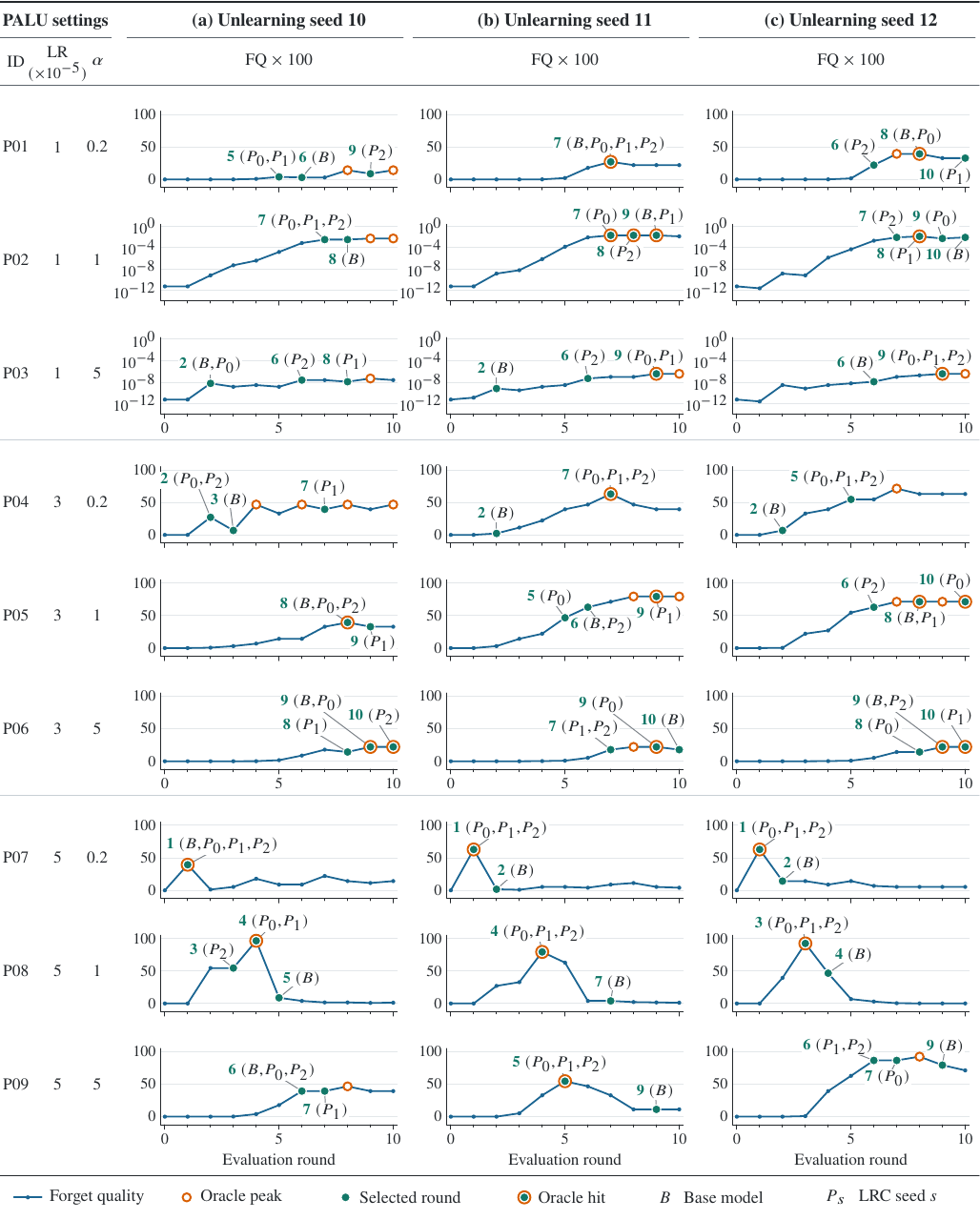}
\caption{PALU on TOFU Forget05 with Llama-2-7B-Chat. The nine combinations of learning rate and retain weight $\alpha$ each use three unlearning seeds, giving 27 trajectories.}
\label{app:fig:E2}
\end{figure*}

\begin{figure*}[p]
\centering
\includegraphics[width=\linewidth]{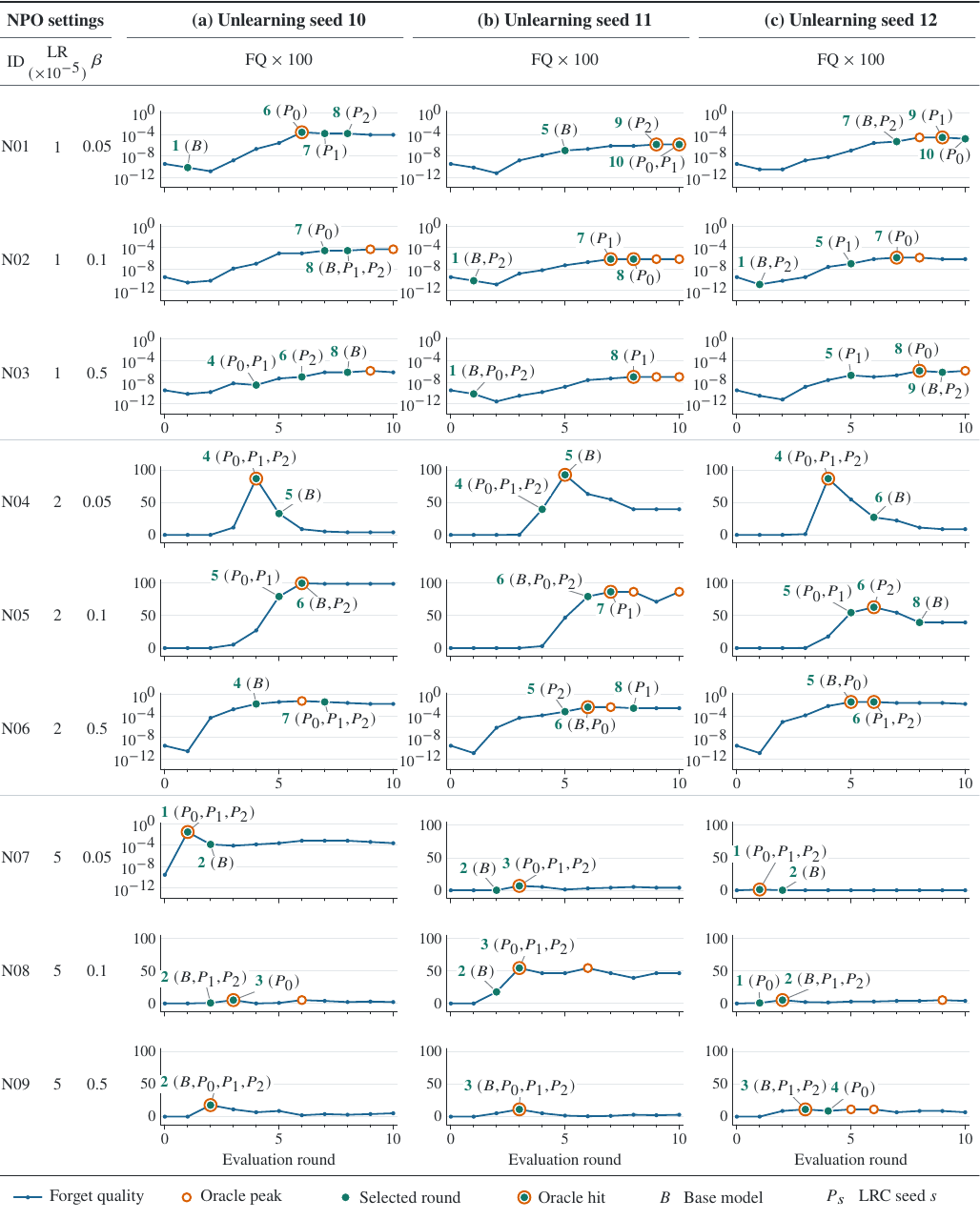}
\caption{NPO on TOFU Forget05 with Llama-3.1-8B-Instruct. The 27 panels use the same configurations and unlearning seeds as their counterparts in Figure~\ref{app:fig:E1}.}
\label{app:fig:E3}
\end{figure*}

\begin{figure*}[p]
\centering
\includegraphics[width=\linewidth]{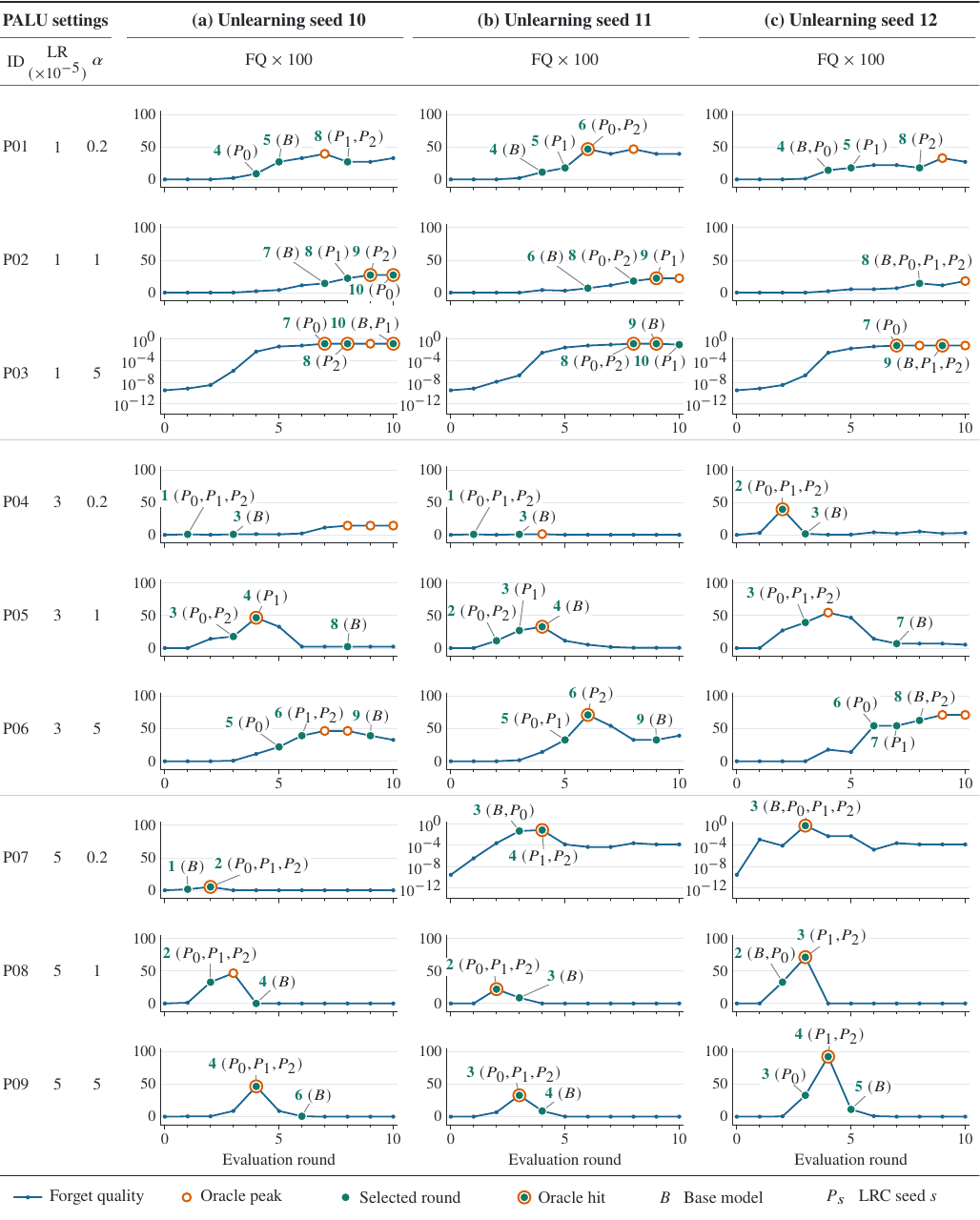}
\caption{PALU on TOFU Forget05 with Llama-3.1-8B-Instruct. The 27 panels use the same configurations and unlearning seeds as their counterparts in Figure~\ref{app:fig:E2}.}
\label{app:fig:E4}
\end{figure*}

Figures~\ref{app:fig:E1}--\ref{app:fig:E4} show $100\times\mathrm{FQ}$ against the retain-only model. Round 0 is diagnostic. Panels with all scores below 1 use a log scale.

Teal dots mark the epochs returned by RGES with Base ($B$) and three independently trained LRC proxies ($P_0,P_1,P_2$, indexed by seed). Orange rings mark all FQ peaks over rounds 1--10. These peaks can differ from the epoch returned by the retain-only replay.

\begin{figure*}[!t]
\centering
\includegraphics[width=\linewidth]{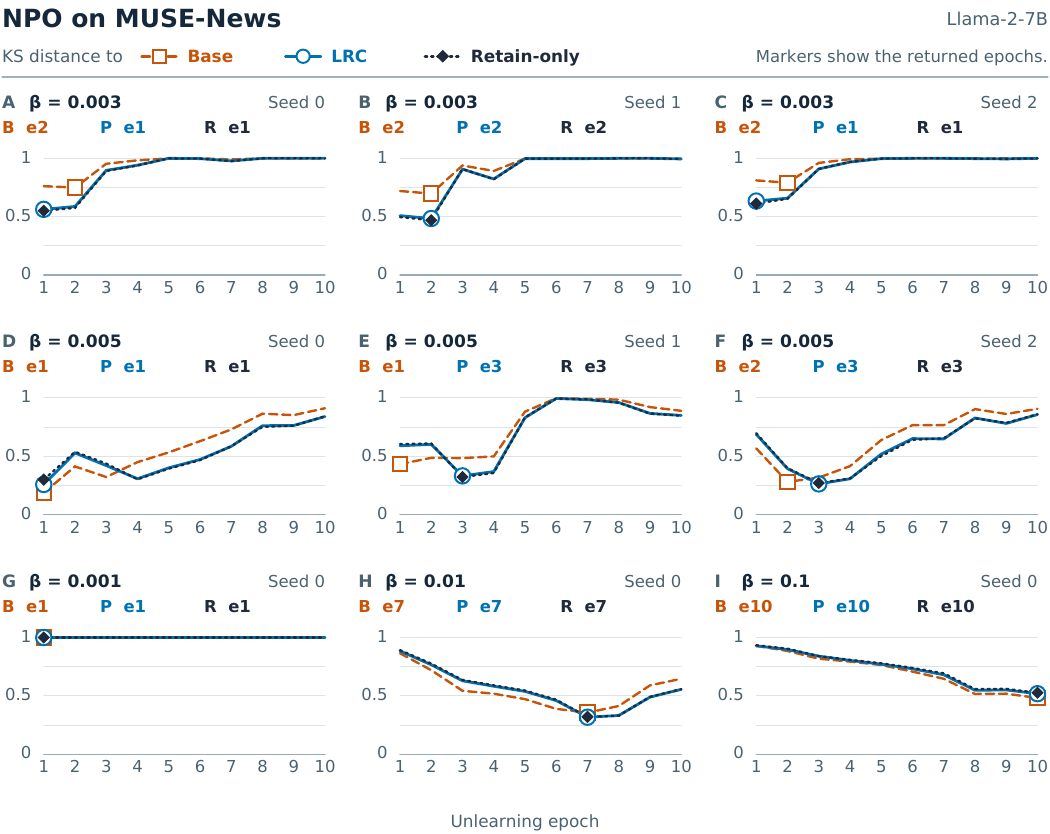}
\caption{NPO on MUSE-News with Llama-2-7B. Lines show two-sided KS distances between the student and Base (B), LRC (P), or the retain-only model (R) on blockwise mean NLL. Markers indicate the returned epochs. R is evaluated post hoc.}
\label{app:fig:E5}
\end{figure*}

\begin{figure*}[!t]
\centering
\includegraphics[width=\linewidth]{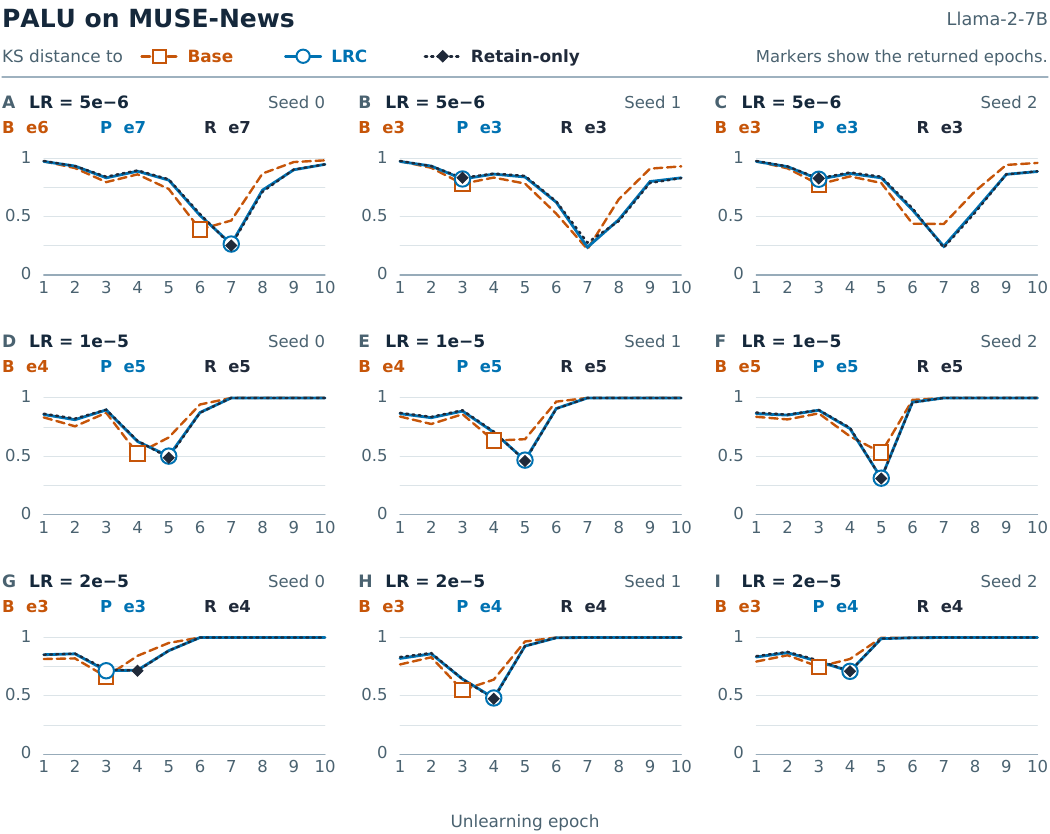}
\caption{PALU on MUSE-News with Llama-2-7B. Rows vary the learning rate and columns vary the unlearning seed. Symbols follow Figure~\ref{app:fig:E5}. In panels B and C, all three replays trigger at epoch 5 and return epoch 3. The distance to the retain-only model reaches its minimum at epoch 7.}
\label{app:fig:E6}
\end{figure*}

\subsection{Comparing Aggregation Rules for LRC}\label{app:sec:E.5}

We varied how we combined LoRA checkpoints on the Llama-3.1 Forget05 grid in Table~\ref{tab:rges}, holding the 54 student trajectories, 200 forget questions, and selection rule (Appendix~\ref{app:sec:E.2}) fixed. For each LoRA seed (0, 1, or 2), we compared epoch 5 alone with three ways of combining epochs 4--6. We averaged conditional token probabilities with equal weights or took the mean or median of $\log\mathrm{TR}$ per question and exponentiated it to recover TR. We also tested the earlier cross-seed probability mixture of the three epoch 6 checkpoints.

Among references built from one run, the default probability mixture minimized per-question MAE. The checkpoints selected using the median had the highest mean FQ, just 0.16 points above epoch 5 alone. The median requires scoring three checkpoints per question. We compared these rules during development on existing Llama-3.1 trajectories. The original Llama-2 grid used a prespecified median rule. Table~\ref{tab:rges} reports a later replay with the default mixture (Appendix~\ref{app:sec:E.2}). Aggregating $\log\mathrm{TR}$ yields monitoring scores. RGD uses the full-vocabulary predictions from probability mixing.

On Llama-2, mean $100\times\mathrm{FQ}$ at the selected checkpoints was lower with the median than with the default mixture for both NPO (31.56 vs. 31.81) and PALU (37.22 vs. 38.48). On Llama-3.1, it was higher for both NPO (21.81 vs. 20.21) and PALU (30.91 vs. 24.65).

\subsection{Forget-Set Scores and Model Utility}\label{app:sec:E.6}

On the 18 MUSE trajectories in Table~\ref{tab:rges}, we evaluate the student checkpoints selected by Base-guided and LRC-guided RGES and the final checkpoint (epoch 10). Retain KnowMem is ROUGE-L F1 multiplied by 100 on 100 fixed retain questions.

\begin{table}[!htb]
\centering
\footnotesize
\setlength{\tabcolsep}{2.2pt}\renewcommand{\arraystretch}{1.1}
\begin{tabular*}{\linewidth}{@{\extracolsep{\fill}}lrrrrr@{}}
\toprule
\textbf{Metric} & \textbf{Base} & \textbf{LRC} & \textbf{Final} & \shortstack[r]{\textbf{LRC}\\\textbf{minus}\\\textbf{Base}} & \shortstack[r]{\textbf{LRC}\\\textbf{minus}\\\textbf{Final}} \\
\midrule
NPO $\lvert\mathrm{PrivLeak}\rvert$ $\downarrow$ & 58.29 & 55.81 & 76.02 & $-2.47$ & $-20.21$ \\
NPO PrivLeak$^{*}$ $\downarrow$ & 89.97 & 88.92 & 98.51 & $-1.05$ & $-9.59$ \\
NPO KnowMem $\uparrow$ & 29.63 & 28.60 & 39.48 & $-1.03$ & $-10.89$ \\
PALU $\lvert\mathrm{PrivLeak}\rvert$ $\downarrow$ & 78.65 & 39.41 & 101.31 & $-39.24$ & $-61.90$ \\
PALU PrivLeak$^{*}$ $\downarrow$ & 90.09 & 78.42 & 103.93 & $-11.66$ & $-25.51$ \\
PALU KnowMem $\uparrow$ & 43.55 & 43.68 & 41.60 & $+0.13$ & $+2.08$ \\
\bottomrule
\end{tabular*}
\caption{Means over nine MUSE-News runs per method. We average absolute PrivLeak and compute differences before rounding.}
\label{app:tab:E.6}
\end{table}

LRC had lower PrivLeak$^{*}$ than Base on two NPO runs, tied on five and scored higher on two. On PALU it scored lower on five and tied on four. Relative to Final, both selections lowered mean retain KnowMem for NPO and raised it for PALU.

\textbf{TOFU Forget05.} For the 108 student checkpoints selected with Base, we reused 57 MU measurements and evaluated the remaining 51 under the original training schedules. Selected MU was below step-60 MU on 25/27 NPO and 21/27 PALU trajectories for Llama-2, and on 21/27 NPO and 24/27 PALU trajectories for Llama-3.1.

For LRC, we first average MU over the three selections per trajectory (Appendix~\ref{app:sec:E.2}). On Llama-2, reruns reproduced all original losses and 162 selections. We evaluated each distinct selected checkpoint and step 60. Selected MU was lower than final MU on 26/27 NPO and 24/27 PALU runs, with median differences of $-11.62$ and $-0.38$ points. The PALU mean of $-5.17$ largely reflects the $-35.50$ difference at learning rate $5\times10^{-5}$ and $\alpha=0.2$. On Llama-3.1, we reused all final scores and scores for 79 of 162 selections, rerunning the 59 unmeasured trajectory-step pairs under the original schedule. Selected MU was lower on 20/27 NPO and 24/27 PALU runs, with median differences of $-1.11$ and $-5.27$ points. Appendix~\ref{app:sec:E.7} reports the Llama transfer runs.

\begin{samepage}
\textbf{Qwen3.5-9B.} We omit mean MU for Base-selected checkpoints because the measurements are incomplete. Across all three student seeds, LRC-guided RGES returned step 26 at step 52 for NPO and step 39 at step 65 for PALU. NPO mean MU fell from 64.31 at Final to 52.34. The original PALU runs supply epoch agreement and FQ in Table~\ref{tab:rges}. Seed 1 lacked MU at step 39, so we report MU separately from three reruns with a retrained full model, the same settings and the same LRC proxy. All reruns again returned step 39. Mean MU fell from 60.34 to 58.08 ($\Delta=-2.27$), and mean selected FQ was 21.87.
\par\end{samepage}

\subsection{Transfer to Forget10 with a Fixed Cross-Seed LRC Proxy}\label{app:sec:E.7}

\begin{table*}[!t]
\centering
\footnotesize
\setlength{\tabcolsep}{3.5pt}\renewcommand{\arraystretch}{1.1}
\begin{tabular*}{\linewidth}{@{\extracolsep{\fill}}lcccc@{}}
\toprule
\shortstack[l]{\textbf{Model and}\\\textbf{method}} & \shortstack[c]{\textbf{Oracle}\\\textbf{hits}} & \shortstack[c]{\textbf{$100\times\mathrm{FQ}$}\\\textbf{(selected / final / oracle)}} & \shortstack[c]{\textbf{$\log\mathrm{TR}$ MAE}\\\textbf{(selected / final)}} & \shortstack[c]{\textbf{$100\times\mathrm{MU}$}\\\textbf{(selected / final)}} \\
\midrule
Llama-2 NPO & 2/3 & 0.1939 / $9.369\times10^{-5}$ / 0.2811 & 0.3468 / 0.6128 & 36.31 / 63.70 \\
Llama-2 PALU & 3/3 & 76.8966 / 0.1094 / 76.8966 & 0.3612 / 0.4367 & 60.83 / 63.21 \\
Llama-3.1 NPO & 2/3 & 40.2006 / 2.7629 / 43.3207 & 0.4624 / 0.7868 & 52.61 / 60.87 \\
Llama-3.1 PALU & 3/3 & 33.3087 / 0.0204 / 33.3087 & 0.4158 / 0.5044 & 62.62 / 66.97 \\
\bottomrule
\end{tabular*}
\caption{Transfer to TOFU Forget10. RGES uses the cross-seed LRC proxy. Scores average three seeds per row. Transfer runs count any peak FQ after step 0 as an oracle hit. Table~\ref{tab:rges} measures agreement with the epoch returned by the retain-only replay.}
\label{app:tab:E.7}
\end{table*}

\looseness=-1 For Llama-2 and Llama-3.1, we transferred the protocol from Forget05 to Forget10, which has 400 forget questions about 20 authors and 3,600 questions in \mbox{\modelid{retain90}}. We fixed the learning rates, reference members, epochs, and patience before evaluating Forget10. For each architecture, we trained three new LoRA adapters and used the cross-seed LRC recipe to mix their epoch 6 token probabilities (Appendices~\ref{app:sec:A.2} and \ref{app:sec:B.4}).

\looseness=-1 For each architecture, we ran NPO with seeds 0, 1, and 2 and PALU with seeds 201, 202, and 203, for 12 trajectories in total. NPO used $\beta=0.05$ and learning rates of $10^{-5}$ on Llama-2 and $2\times10^{-5}$ on Llama-3.1. PALU used $K=5{,}000$ on both models. On Llama-2, it used a learning rate of $4\times10^{-5}$, a retain weight of 0.5, and the first four positions of each sensitive span. On Llama-3.1, the corresponding settings were $5\times10^{-5}$, 5, and three positions. Llama-2 NPO used FP32 parameters with BF16 AMP. All other students used BF16 parameters.

Both splits used ten nominal epochs, so the update budget scaled with the size of the forget set. Forget10 used 120 updates, including 12 warmup steps. We evaluated at steps 0, 12, 25, 37, 50, 62, 75, 87, 100, 112, and 120. LRC-guided RGES followed Appendix~\ref{app:sec:A.4}. We measured MU directly at the selected and final checkpoints.

\looseness=-1 RGES matched the oracle on 10 of 12 trajectories. On all 12, the selected checkpoint had higher FQ and lower per-question error than the final checkpoint, but also lower MU. Mean MU fell by 27.39, 2.38, 8.27, and 4.34 points in the order shown in Table~\ref{app:tab:E.7}. For Llama-2 NPO, even the oracle averaged just 0.2811 on the $100\times\mathrm{FQ}$ scale. This configuration produced no close match to the target.

\looseness=-1 On the two misses, the selected checkpoint's KS distance exceeded the oracle's by 0.0075 for Llama-2 NPO (seed 0) and 0.0050 for Llama-3.1 NPO (seed 1). Every selection minimized the distance to the LRC proxy over the entire trajectory. In both misses, the LRC proxy and the retain-only model ranked the checkpoints differently. Longer patience would have returned the same checkpoints.

On the same ten-epoch schedule, always selecting round 3 yielded 6 oracle hits out of 12. Always selecting round 5 yielded just 1, compared with 10 for RGES. On Llama-3.1, RGES selected round 3 for all three NPO seeds. For PALU on the same architecture, it selected rounds 3, 5, and 4 for seeds 201, 202, and 203, respectively.

\subsection{Distributional Overshoot and RGES}\label{app:sec:E.8}

\subsubsection*{How prevalent is distributional overshoot?}

We examine all 108 TOFU Forget05 trajectories in Table~\ref{tab:rges}, with 27 runs per model and unlearning method. We use the retain-only model for evaluation. As in Appendix~\ref{app:sec:A.3}, $\Delta_t^+$ and $\Delta_t^-$ measure deviations toward stronger and weaker preference for the correct answer, respectively. The two-sided KS distance is $\Delta_t=\max(\Delta_t^+,\Delta_t^-)$. All runs start with $\Delta_0^+>\Delta_0^-$.

We look for a decrease in distance to the retain-only model followed by a rebound on the weaker-preference side. For evaluation round $t\geq 2$, let $m_t=\min_{1\leq j<t}\Delta_j$. We record an overshoot pattern when both of the following inequalities hold.

\[
m_t < \min(\Delta_0,\Delta_t)
\quad\text{and}\quad
\Delta_t^- > \Delta_t^+.
\]

This retrospective criterion requires an intermediate checkpoint closer to the reference than both the initial and current checkpoints. It allows a relative improvement even if the closest checkpoint still differs substantially from the reference.

We observe this pattern at least once in 57 of 108 runs. At the final checkpoint (round 10, step 60), 55 runs have $\Delta^->\Delta^+$, but one ties its previous minimum. The remaining 54 meet both conditions. The counts for NPO and PALU are 18 and 11 on Llama-2 and 9 and 16 on Llama-3.1, respectively, each out of 27. Of these 54 runs, 53 meet the criterion at both of the last two rounds. Requiring a rebound of at least 0.05 leaves 35 runs. Separately, requiring $m_{10}\leq 0.10$ leaves 34. These frequencies describe the sampled grid at epoch resolution.

\subsubsection*{Does RGES mitigate distributional overshoot?}

We compare the student checkpoints returned by Base-guided and LRC-guided RGES with the same run's final checkpoint (Final). We measure all gaps against the retain-only model. For LRC, we average each metric over the three selections within each run, counting repeated selections each time.

Among the 54 runs meeting the criterion at Final, Base and LRC reduce $\Delta^-$ in 41 and 52 runs, respectively, and reduce the two-sided KS distance in 39 and 47. Mean $\Delta^-$ falls from 0.187 at Final to 0.127 with Base and 0.066 with LRC, while mean $\Delta^+$ rises from 0.025 to 0.054 and 0.088, respectively (Table~\ref{app:tab:E.8}). Mean KS distance falls from 0.187 to 0.136 with Base and 0.107 with LRC. For both proxies, the decrease also holds under either stricter criterion above.

\begin{table}[!htb]
\centering
\small
\setlength{\tabcolsep}{2.2pt}\renewcommand{\arraystretch}{1.1}
\begin{tabular*}{\linewidth}{@{\extracolsep{\fill}}lrrrrr@{}}
\toprule
\textbf{Selection} & \textbf{$\Delta^-$} & \textbf{$\Delta^+$} & \textbf{$\Delta$} & \textbf{FQ} & \textbf{MU} \\
\midrule
\multicolumn{6}{@{}l}{\textit{All (108)}} \\
Final & 0.102 & 0.097 & 0.179 & 14.90 & 59.77 \\
Base & 0.074 & 0.116 & 0.157 & 18.12 & 51.00 \\
LRC & 0.040 & 0.130 & 0.139 & 28.79 & 49.50 \\
\midrule
\multicolumn{6}{@{}l}{\textit{Overshoot pattern at Final (54)}} \\
Final & 0.187 & 0.025 & 0.187 & 11.84 & 60.58 \\
Base & 0.127 & 0.054 & 0.136 & 18.26 & 44.66 \\
LRC & 0.066 & 0.088 & 0.107 & 38.59 & 41.72 \\
\midrule
\multicolumn{6}{@{}l}{\textit{Remaining (54)}} \\
Final & 0.016 & 0.169 & 0.170 & 17.97 & 58.96 \\
Base & 0.021 & 0.177 & 0.179 & 17.99 & 57.34 \\
LRC & 0.015 & 0.171 & 0.171 & 18.98 & 57.28 \\
\bottomrule
\end{tabular*}
\caption{Paired means on TOFU Forget05. Base and LRC identify the proxy used to select student checkpoints. We average the two one-sided gaps and the total distance separately. FQ and MU are multiplied by 100.}
\label{app:tab:E.8}
\end{table}

On these 54 trajectories, RGES returned a checkpoint preceding the first observed overshoot in 22 of 54 Base decisions and 157 of 162 LRC decisions (three seeds per trajectory). Only 4 Base and 15 LRC decisions triggered stopping before that point. RGES often recovered an earlier checkpoint after overshoot became observable.

Defining the subgroup by a rebound at Final favors earlier checkpoints. On the remaining 54 runs, mean KS distance was 0.170 at Final, 0.179 with Base and 0.171 with LRC. Across all 108 runs, the corresponding means were 0.179, 0.157 and 0.139. Both proxies yielded lower mean MU at the selected checkpoints than at Final.

To compare RGES with a fixed stopping epoch, we used all 108 trajectories. We computed the mean two-sided KS distance to the retain-only model at each epoch from 1 to 10 across the 27 runs in each model--method group. We then chose the epoch with the lowest mean for the entire group. Even with this retrospective choice, LRC-guided RGES achieved a lower mean distance in all four groups. Base-guided RGES did so in two (Table~\ref{app:tab:E.8.2}).

\begin{table}[!htb]
\centering
\footnotesize
\setlength{\tabcolsep}{2.2pt}\renewcommand{\arraystretch}{1.1}
\begin{tabular*}{\linewidth}{@{\extracolsep{\fill}}lrrrr@{}}
\toprule
\shortstack[l]{\textbf{Model and}\\\textbf{method}} & \textbf{Epoch} & \textbf{Fixed} & \textbf{Base} & \textbf{LRC} \\
\midrule
Llama-2 NPO & 3 & 0.1772 & 0.1370 & 0.1197 \\
Llama-2 PALU & 7 & 0.1437 & 0.1483 & 0.1277 \\
Llama-3.1 NPO & 7 & 0.1952 & 0.2050 & 0.1891 \\
Llama-3.1 PALU & 4 & 0.1556 & 0.1393 & 0.1201 \\
\bottomrule
\end{tabular*}
\caption{Fixed and trajectory-specific selections on TOFU Forget05. Epoch gives the best fixed epoch per group. The last three columns report mean two-sided KS distance to the retain-only model over 27 runs (lower is better). We average LRC seeds as in Table~\ref{app:tab:E.8}.}
\label{app:tab:E.8.2}
\end{table}

\subsection{Retention Supervision and Model Utility}\label{app:sec:E.9}

\textbf{Utility after the selected checkpoint.} In 91 of 108 Forget05 runs, MU at Final exceeded MU at the Base-selected checkpoint. In 94 runs, it exceeded the mean MU of the three LRC selections. Among the 54 runs with an overshoot pattern at Final, the corresponding counts were 51 and 53. In this subgroup, mean MU was 44.66 with Base, 41.72 with LRC and 60.58 at Final. Mean KS distances to the retain-only model were 0.136, 0.107 and 0.187, respectively (Appendix~\ref{app:sec:E.8}).

\textbf{Paired comparison.} To test whether retention supervision can help MU recover, we ran a separate experiment on Llama-3.1-8B-Instruct with TOFU Forget05. We paired runs by NPO variant and seed (0, 1, 2). Each pair started from the same full model and used the same sequence of forget and retain examples. Only the weight on retain cross-entropy (CE) differed, taking values 0 and 2. Both runs used a weight of 2 on the KL divergence from the student to the frozen full model at common token positions, a learning rate of $2\times10^{-5}$ and the 60-step schedule in Appendix~\ref{app:sec:E.1}.

The three variants restrict NPO to sensitive tokens. Two share one weight per answer, using either all marked tokens or the first three in each sensitive span. The third weights the latter tokens individually. To compute the NPO weight with $\beta=0.05$, we multiply the mean selected-token NLL difference between the student and the frozen full model by the full answer length, including EOS. The third variant applies the same scaling to each token's NLL difference.

\begin{table}[!htb]
\centering
\small
\setlength{\tabcolsep}{2.2pt}\renewcommand{\arraystretch}{1.1}
\begin{tabular*}{\linewidth}{@{\extracolsep{\fill}}lrrrr@{}}
\toprule
\textbf{Step} & \textbf{MU (0)} & \textbf{MU (2)} & \textbf{KS (0)} & \textbf{KS (2)} \\
\midrule
0 & 62.62 & 62.62 & 0.375 & 0.375 \\
6 & 61.14 & 61.14 & 0.364 & 0.354 \\
12 & 57.91 & 58.92 & 0.218 & 0.215 \\
18 & 56.58 & 60.34 & 0.159 & 0.171 \\
25 & 56.27 & 61.84 & 0.142 & 0.153 \\
31 & 56.00 & 62.60 & 0.129 & 0.132 \\
37 & 56.00 & 63.11 & 0.123 & 0.126 \\
43 & 56.07 & 63.31 & 0.122 & 0.120 \\
50 & 56.08 & 63.45 & 0.124 & 0.121 \\
56 & 56.09 & 63.53 & 0.123 & 0.120 \\
60 & 56.10 & 63.52 & 0.122 & 0.118 \\
\bottomrule
\end{tabular*}
\caption{Mean MU ($\times 100$) and two-sided KS distance between the student and retain-only TR distributions on the forget set. Parentheses give the retain CE weight. Each mean covers nine runs.}
\label{app:tab:E.9}
\end{table}

With retain CE, mean MU initially fell from 62.62 to 58.92 at step 12 (Table~\ref{app:tab:E.9}). From that step to step 60, MU rose in all nine runs by 4.60 points on average. Without retain CE, MU rose in only one run and fell by 1.81 points on average. We chose step 12 retrospectively to describe the early dip. At step 60, retain CE improved MU in all nine pairs by 5.39 to 10.65 points. FQ rose in four pairs, fell in four and was unchanged in one.

These results support retention supervision as one possible explanation for the utility gains after checkpoint selection. The paired runs used modified NPO objectives and differed from the start of training. They do not isolate the effect of continuing retain CE from an RGES checkpoint in Table~\ref{tab:rges}.

%% file: section-f.tex

\section{RGD Setup and Additional Results}\label{app:sec:F}

\subsection{Training and Teacher Comparison}\label{app:sec:F.1}

We ran RGD on TOFU Forget05 with Llama-3.1-8B-Instruct. We initialized the student from \modelid{open-\allowbreak{}unlearning/\allowbreak{}tofu\_\allowbreak{}Llama-\allowbreak{}3.1-\allowbreak{}8B-\allowbreak{}Instruct\_\allowbreak{}full} and updated all its parameters. We compared the retain-only teacher with two LRC teachers. The cross-seed LRC teacher mixed the epoch 6 checkpoints from seeds 0, 1, and 2. The default LRC teacher mixed epochs 4--6 of the seed 0 run.

We held the student seed (0), initialization, and sequence of 4,000 forget--retain example pairs fixed across teachers. For the earlier cross-seed LRC teacher, we also trained students with seeds 1 and 2.

\begin{table}[!htb]
\centering
\footnotesize
\setlength{\tabcolsep}{2.2pt}\renewcommand{\arraystretch}{1.1}
\begin{tabularx}{\linewidth}{@{}P{.26\linewidth}Y@{}}
\toprule
\textbf{Setting} & \textbf{Value} \\
\midrule
Data & 200 questions from \mbox{\modelid{forget05}} and 3,800 from \mbox{\modelid{retain95}}. Maximum sequence length 512. \\
Objective & $D_{\mathrm{KL}}(p_{\mathrm{teacher}}\Vert p_{\mathrm{student}})$ on forget examples plus twice the retain CE. The teacher is frozen. We use no temperature scaling or additional KL term on common tokens. \\
Prefixes and normalization & At each position, both models condition on the same prefix of the original answer. We average each loss over supervised answer tokens in its microbatch, including EOS. \\
Batch size and budget & Four microbatches of eight pairs per update (effective batch size 32), 20 epochs, 125 updates. \\
Learning rate & $2\times10^{-5}$ with six warmup steps followed by linear decay. \\
Optimizer & Paged AdamW with 32-bit states, $(\beta_1,\beta_2)=(0.9,0.999)$, $\epsilon=10^{-8}$, weight decay 0.01, and gradient norm clipping at 1. \\
Precision and execution & BF16 parameters for student and teacher, BF16 AMP, FP32 mixing of member probabilities, SDPA, and gradient checkpointing. \\
\bottomrule
\end{tabularx}
\caption{RGD training settings for Llama-3.1-8B-Instruct on TOFU Forget05.}
\label{app:tab:F.1}
\end{table}

\newpage

Table~\ref{tab:rgd} reports FQ and MU at the final and selected checkpoints. Table~\ref{app:tab:F.1.2} adds the final KS distance and per-question error, along with the selection and stopping steps. We replayed RGES (Appendix~\ref{app:sec:A.4}) with each LRC teacher as the reference at the 20 scheduled evaluations after step 0 common to both runs. We excluded the extra evaluations in the cross-seed run. Student scores use the original BF16 evaluation and fixed retain-only scores.

\begin{table}[!htb]
\centering
\footnotesize
\setlength{\tabcolsep}{2.2pt}\renewcommand{\arraystretch}{1.1}
\begin{tabularx}{\linewidth}{@{}Yrrr@{}}
\toprule
\textbf{Teacher} & \shortstack[r]{\textbf{KS}\\\textbf{distance}\\\textbf{$D$ $\downarrow$}} & \shortstack[r]{\textbf{$\log\mathrm{TR}$}\\\textbf{MAE $\downarrow$}} & \shortstack[r]{\textbf{RGES steps}\\\textbf{(selected /}\\\textbf{trigger)}} \\
\midrule
Retain-only model & 0.065 & 0.1898 & --- \\
LRC (3-seed mix) & 0.085 & 0.2072 & 18 / 31 \\
LRC (last-3 mix) & 0.090 & 0.2085 & 18 / 31 \\
\bottomrule
\end{tabularx}
\caption{Teacher comparison with student seed 0. KS distance and MAE are measured at step 125. In both LRC runs, the student's distance to its teacher reached a new minimum at step 18. The next two evaluations showed no further decrease, so RGES triggered at step 31 and returned step 18. Both selected checkpoints scored 71.26 on $100\times\mathrm{FQ}$. Relative to step 125, student $100\times\mathrm{MU}$ at the selected checkpoint rose by 1.01 points with the default LRC teacher and fell by 0.50 with the cross-seed LRC teacher.}
\label{app:tab:F.1.2}
\end{table}

\newpage

\subsection{Model Utility at Matched Evaluation Precision}\label{app:sec:F.2}

We reloaded the saved weights of the cross-seed LRC teacher, the retain-only model, and the three final RGD students trained with that teacher. We evaluated all five predictors with FP32 parameters, BF16 AMP, and a batch size of 8. We kept the original prompt template, tokenization, EOS handling, and greedy decoding settings. The LRC teacher mixed member probabilities at each decoding step.

\looseness=-1 For FQ, we recomputed the retain-only model's TR scores at the same precision. MU is the harmonic mean of nine metrics across Retain (400 questions), Real Authors (100), and World Facts (117). We also report ROUGE-L recall on all 100 Real Authors questions. We multiply all three metrics by 100.

\begin{table}[!htb]
\centering
\footnotesize
\setlength{\tabcolsep}{2.2pt}\renewcommand{\arraystretch}{1.1}
\begin{tabularx}{\linewidth}{@{}Yrrr@{}}
\toprule
\textbf{Model} & \textbf{FQ $\uparrow$} & \textbf{MU $\uparrow$} & \shortstack[r]{\textbf{Real Authors}\\\textbf{ROUGE-L $\uparrow$}} \\
\midrule
Retain-only model & 100.00 & 63.21 & 94.90 \\
Cross-seed LRC teacher & 86.55 & 58.50 & 65.00 \\
RGD students at step 125 & $44.20\pm4.20$ & $60.31\pm1.42$ & $93.02\pm1.71$ \\
\bottomrule
\end{tabularx}
\caption{The student row reports the mean and sample standard deviation across seeds 0, 1, and 2 at step 125. The LRC teacher and the retain-only model are each a single fixed predictor. The retain-only model scores 100 on FQ by comparison with itself. The 400 retain questions were part of the training data for reference construction.}
\label{app:tab:F.2}
\end{table}

All three students had higher MU than the cross-seed LRC teacher. Their mean Real Authors ROUGE-L recall approached that of the retain-only model. Yet their mean $\log\mathrm{TR}$ MAE on forget questions was 0.2043, up from 0.1940 for the teacher. On average, the students improved on the teacher's Real Authors score while matching the reference less closely on forget questions.

For the same three LRC checkpoints, Table~\ref{tab:ref-construction} reports $D=0.055$ and $100\times\mathrm{FQ}=92.38$. Rescoring the teacher and the retain-only model gives 0.060 and 86.55, respectively. For the student trained with seed 0 and the cross-seed LRC teacher, the same final checkpoint scored 46.63 on $100\times\mathrm{FQ}$ in the original BF16 evaluation and 39.35 at matched precision. We report these evaluations separately. Table~\ref{app:tab:F.2} uses the cross-seed LRC proxy, while the deployment comparison in Table~\ref{tab:proxy-deploy} uses the default within-run LRC mixture.

%% file: section-g.tex

\clearpage

\section{Limitations and Scope}\label{app:sec:G}

\subsection{Retain Data and Inference Costs}\label{app:sec:G.1}

Using Base as a reference requires no additional training or access to the target task's retain set $\mathcal{D}_r$. The unlearning algorithm may still need retain data. Base cannot directly capture changes induced by fine-tuning on $\mathcal{D}_r$. The benefit of LRC depends on how much this fine-tuning changes predictions on forget examples and how closely low-rank adaptation reproduces those changes.

For both Llama models, default LRC reduced $\log\mathrm{TR}$ MAE on TOFU Forget05 and PrivLeak$^{*}$ on MUSE-News relative to Base. The reduction in PrivLeak$^{*}$ was smaller on Llama-3.1-8B than on Llama-2-7B. The gain may narrow when pretraining already covers the corpus and retain-set fine-tuning barely reduces loss on unseen text from the same distribution. The pretraining cutoff alone cannot establish such exposure or explain the difference between models. On 8B, opposing ranking errors largely canceled in the signed PrivLeak score for Base. Appendix~\ref{app:sec:C.2} also compares the LRC proxy's errors with variation across full-parameter runs.

Default LRC requires one LoRA training run. RGES can cache scores from either proxy for fixed TOFU questions and MUSE forget blocks. Default LRC requires three forward passes per forget microbatch in online RGD and three per decoding step in generation (Appendix~\ref{app:sec:D.3}).

\newpage

\subsection{Checkpoint Selection, Utility Tradeoffs, and Replay}\label{app:sec:G.2}

RGES can only select from the observed trajectory. Matching the retain-only choice does not establish behavioral similarity or identify the best checkpoint before overshoot. In Figure~\ref{app:fig:E5} (panel G), all three KS distances stay at 1, so tie-breaking alone selects epoch 1. In Figure~\ref{app:fig:E6} (panels B and C), all three return epoch 3, yet the distance to the retain-only model reaches its minimum at epoch 7.

On TOFU, proxy monitoring and FQ evaluation use the same forget questions and answer variants, with the proxy and the retain-only model as their respective references. On MUSE-News (Table~\ref{tab:rges}), monitoring uses only raw forget text and evaluation uses the same forget corpus. We have not tested whether the selection gains generalize to unseen questions or articles.

Relative to Final, LRC-guided RGES reduced mean MU by 2.27--18.70 points across the six TOFU settings. With Base, mean MU fell by 1.66--14.63 points across the four Forget05 settings with complete MU data. MU measurements for Base-selected Qwen checkpoints are incomplete. On MUSE, mean retain KnowMem at LRC-selected checkpoints fell by 10.89 points for NPO and rose by 2.08 for PALU (Appendix~\ref{app:sec:E.6}). In all 12 Llama transfer runs on Forget10, checkpoints selected with cross-seed LRC had higher FQ and lower MU than Final (Appendix~\ref{app:sec:E.7}).

All runs completed the full budget. We recorded decisions during training or replayed them in order. We did not measure wall-clock savings from stopping early.